\pdfoutput=1
\documentclass[10pt]{article}

\usepackage[preprint]{tmlr}

\usepackage[utf8]{inputenc}
\usepackage{amsmath}
\usepackage{amssymb}      %
\usepackage{graphicx}
\usepackage{booktabs}
\usepackage{microtype}
\usepackage[dvipsnames]{xcolor}
\usepackage{colortbl}     %
\usepackage{longtable}    %
\usepackage{placeins}     %
\usepackage{needspace}
\usepackage{float}
\usepackage{hyperref}
\hypersetup{hidelinks}
\usepackage{url}
\usepackage{algorithm}
\usepackage{algpseudocode}   %
\usepackage{titletoc}
\usepackage{enumitem}

\graphicspath{{figures/}}

\newcommand{\pOrdPlainMean}{$+0.224$}
\newcommand{\pOrdPlainCI}{[$+0.113$, $+0.327$]}
\newcommand{\pCatPlainMean}{$-0.025$}
\newcommand{\pCatPlainCI}{[$-0.139$, $+0.085$]}
\newcommand{\pOrdCtrlPlainMean}{$+0.026$}
\newcommand{\pOrdCtrlPlainCI}{[$-0.040$, $+0.095$]}
\newcommand{\pCatCtrlPlainMean}{$+0.049$}
\newcommand{\pCatCtrlPlainCI}{[$-0.064$, $+0.162$]}
\newcommand{\pOrdHeboSwapMean}{$+0.149$}
\newcommand{\pOrdHeboSwapCI}{[$+0.052$, $+0.245$]}
\newcommand{\pCatHeboSwapMean}{$+0.024$}
\newcommand{\pCatHeboSwapCI}{[$-0.147$, $+0.194$]}
\newcommand{\pCatCtrlHeboSwapMean}{$-0.380$}
\newcommand{\pCatCtrlHeboSwapCI}{[$-0.507$, $-0.258$]}
\newcommand{\pOrdHeboPFNMean}{$+0.237$}
\newcommand{\pOrdHeboPFNCI}{[$+0.137$, $+0.333$]}
\newcommand{\pOrdHeboGPMean}{$+0.311$}
\newcommand{\pOrdHeboGPCI}{[$+0.203$, $+0.418$]}
\newcommand{\pOrdCtrlHeboPFNMean}{$+0.319$}
\newcommand{\pOrdCtrlHeboPFNCI}{[$+0.246$, $+0.392$]}
\newcommand{\pOrdCtrlHeboGPMean}{$+0.346$}
\newcommand{\pOrdCtrlHeboGPCI}{[$+0.276$, $+0.414$]}
\newcommand{\pOrdCtrlHeboSwapMean}{$0.000$}
\newcommand{\pOrdCtrlHeboSwapCI}{[$-0.077$, $+0.074$]}
\newcommand{\pCatHeboPFNMean}{$+0.422$}
\newcommand{\pCatHeboPFNCI}{[$+0.276$, $+0.562$]}
\newcommand{\pCatHeboGPMean}{$+0.373$}
\newcommand{\pCatHeboGPCI}{[$+0.224$, $+0.520$]}
\newcommand{\pConfPFNMean}{$+0.013$}
\newcommand{\pConfPFNCI}{[$-0.103$, $+0.126$]}
\newcommand{\pConfGPMean}{$+0.087$}
\newcommand{\pConfGPCI}{[$-0.038$, $+0.212$]}
\newcommand{\pConfGainDiffMean}{$-0.074$}
\newcommand{\pConfGainDiffCI}{[$-0.247$, $+0.094$]}

\newcommand{\rfSecPerIter}{7.4}

\title{\texorpdfstring{Order or Not: TabPFN in\\
Mixed-Variable Bayesian Optimization for Engineering Design}{Order or Not: TabPFN in Mixed-Variable Bayesian Optimization for Engineering Design}}

\author{\name Christophe Hatterer \email chatterer@ethz.ch \\
      \addr Department of Mechanical and Process Engineering, ETH Z{\"u}rich, Switzerland
      \AND
      \name Rosen Ting-Ying Yu \email rosenyu@mit.edu \\
      \addr Department of Mechanical Engineering, Massachusetts Institute of Technology, USA
      \AND
      \name Faez Ahmed \email faez@mit.edu \\
      \addr Department of Mechanical Engineering, Massachusetts Institute of Technology, USA}

\begin{document}
\maketitle

\begin{abstract}
Bayesian optimization (BO) uses surrogate models to reduce the number of expensive evaluations in engineering design. These problems combine continuous geometry with ordered catalog levels or unordered material and component choices, but the benefit of pretrained tabular surrogates in these mixed spaces remains unclear. We compare frozen TabPFN and Gaussian process (GP) surrogates across 13 configurations on 33 analytical benchmarks: 8 ordinal engineering, 4 new categorical engineering and 21 synthetic problems. The categorical engineering constructions add material, cross-section or head-type choices to established design formulations. Each configuration is evaluated with 10 seeds and 200 sequential evaluations after initialization, using plain, trust-region or HEBO search. We assess the recorded benchmark penalty responses through shared empirical targets, paired final responses and problem-level uncertainty. Under plain search, TabPFN reaches the ordinal engineering target in 43 of 80 runs, compared with 25 for GP, and finishes with a lower response in 50 paired runs, versus 6 GP wins and 24 ties. Within HEBO, the corresponding target counts are 62 and 50, although the advantage depends on target construction and problem composition. On categorical engineering, each HEBO configuration improves the final response over its plain counterpart in 38 of 40 runs, while the surrogate preference remains unresolved. These results identify where TabPFN helps on the tested suite and show why surrogate choice must be assessed together with the search configuration. The benchmark constructions and evaluation protocol support further mixed-variable engineering comparisons.
\end{abstract}

\section{Introduction}\label{sec:intro}
Engineering design optimization combines expensive evaluations with mixed design variables. Assessing a design can require costly simulation, making the choice of each evaluation consequential \citep{peherstorfer2018multifidelity,tran2019constrained,ghoreishi2021catheter}. A speed reducer, for example, couples an integer tooth count to continuous dimensions under mechanical constraints \citep{golinski1973speed_reducer}.

Bayesian optimization (BO) uses a probabilistic surrogate and acquisition function to choose the next evaluation \citep{jones1998efficient,shahriari2016taking,garnett2023bayesian}. Gaussian processes (GPs) are established surrogates; prior-data fitted networks offer pretrained predictors whose weights remain fixed while conditioning on observations \citep{muller2022transformers,hollmann2024tabpfn}. Ordered counts and catalog levels carry different information from unordered material or component labels \citep{garrido2020dealing,zhang2020lvgp}. These pretrained predictors have already been studied for BO and constrained engineering optimization \citep{muller2023pfns4bo,yu2025constrained,qian2025mvbo}; the practical question is where TabPFN configurations help and how that benefit depends on the surrounding search.

We ask: \emph{When does TabPFN improve mixed-variable engineering optimization, and does that advantage persist within a different search approach?}

We compare TabPFN and GP on 8 ordinal and 4 categorical engineering benchmarks, with 21 synthetic benchmarks, first in plain search and then within trust-region and HEBO configurations. The categorical engineering problems add material, cross-section or head-type choices to established design formulations. We also ask how to assess these choices on a small suite whose problems differ in objective scale, constraints and discrete structure. Repeated seeds measure variation on these problems; they do not add independent engineering applications.

\begin{figure}[!htbp]
\centering
\includegraphics[width=0.85\linewidth]{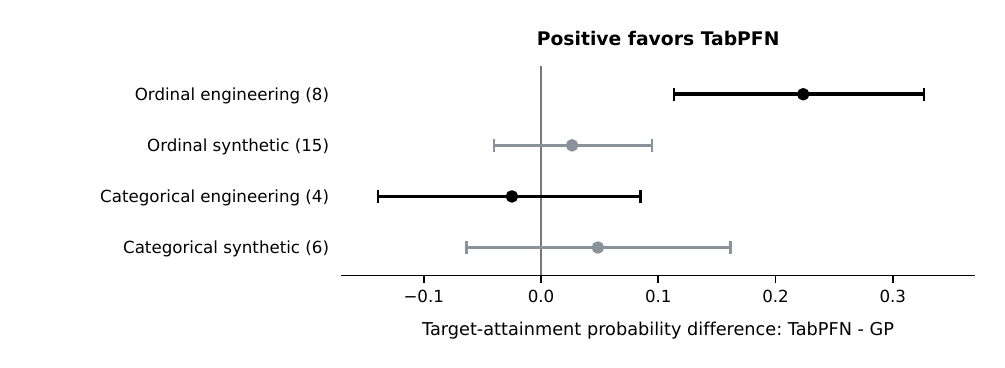}
\caption{Plain-search TabPFN--GP target-attainment differences: fitted means and central 95\% credible intervals, with equal problem weighting. Positive favors TabPFN. The ordinal engineering estimate is positive; the other groups remain unresolved. Responses include benchmark penalties; the categorical pair also differs in encoding.}
\label{fig:plain-revision}
\end{figure}

Plain TabPFN has a fitted attainment-rate difference of 0.224 [0.113,0.327] relative to GP on ordinal engineering problems and finishes ahead in 50 of 80 paired runs, with 6 GP wins and 24 ties. At the primary target, the within-HEBO estimate favors TabPFN by an attainment-rate difference of 0.149 [0.052,0.245], with sensitivity to target construction and problem composition (Appendix~\ref{app:lomo}). On categorical engineering, each HEBO configuration improves the penalty response over its plain counterpart in 38 of 40 runs, while the within-HEBO surrogate preference remains unresolved. Figure~\ref{fig:plain-revision} places the plain comparison alongside the synthetic benchmarks.

\Needspace{5\baselineskip}
The paper has three contributions:
\begin{enumerate}
\item We compare frozen TabPFN and GP under plain search on 33 benchmark problems: 21 synthetic benchmarks, 8 ordinal engineering problems and 4 newly created categorical engineering problems. The study examines target attainment, paired final responses and improvement magnitude. The suite and regime grouping provide the design for this comparison.
\item We compare complete GP and TabPFN configurations across plain, trust-region and HEBO search, together with seven additional configuration comparisons. The primary ordinal engineering attainment estimate favors TabPFN within HEBO, with sensitivity to target tolerance, references and outcome; on categorical engineering, HEBO improves both configurations while their surrogate preference remains unresolved.
\item We document a reusable evaluation protocol for small, heterogeneous engineering suites, combining shared within-instance targets, paired final responses and problem-level uncertainty. Checks on references, priors, seeds, problem composition and improvement magnitude expose dependence on the observed evidence.
\end{enumerate}

\section{Background and related work}\label{sec:background}
\subsection{Ordered and unordered choices}\label{sec:bg-regimes}
We distinguish ordinal-plus-continuous (OPC) and categorical-plus-continuous (CPC) spaces. An ordinal variable has a meaningful order, as with tooth counts or plate gauges. A categorical (nominal) variable identifies alternatives with no natural numerical distance, such as with materials or section types. Both occur alongside continuous geometry \citep{garrido2020dealing,zhang2020lvgp,zhang2020bomaterials,mathern2021structural}. Our CPC group includes problems with additional ordered variables when the unordered choice is the feature being examined; this is a grouping convention, not a claim that those problems contain only 2 variable types.

\begin{figure}[!htbp]
\centering
\includegraphics[width=0.95\linewidth]{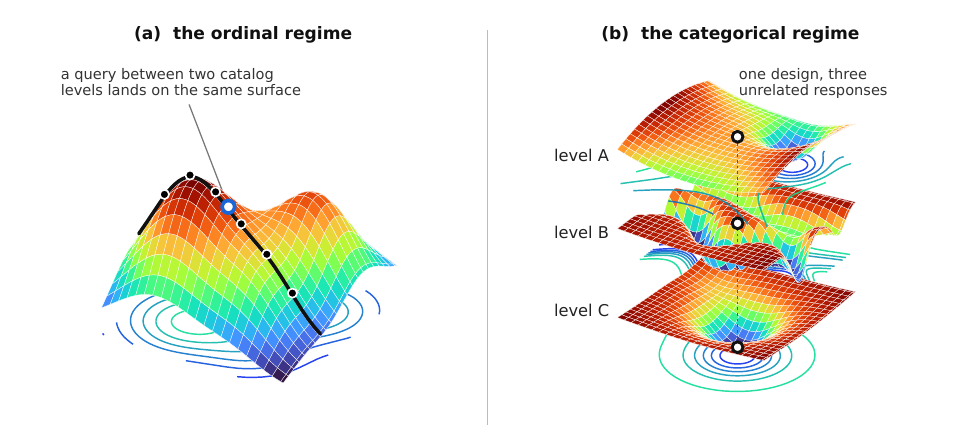}
\caption{Ordered and nominal choices alongside continuous dimensions. Ordered levels have a meaningful sequence, but the illustrated continuous extension requires justification. Nominal alternatives index separate response surfaces without a natural numerical distance.}
\label{fig:tworegimes}
\end{figure}

An ordered set of levels does not make the objective between them smooth or make interpolation physically meaningful. Integer-aware BO therefore distinguishes the valid levels from a continuous relaxation \citep{garrido2020dealing}. Conversely, physical descriptors can supply useful information about categorical alternatives \citep{iyer2022descriptor,zhang2020lvgp}. Figure~\ref{fig:tworegimes} illustrates the distinction used to organize the benchmark suite. Variable type organizes our experiments without determining which surrogate should win. Our engineering problems have 3 to 10 variables. Large combinatorial and conditional spaces lie outside the main engineering comparison \citep{oh2019combinatorial,baptista2018bocs,papenmeier2023bounce}.

\subsection{Surrogates and search}\label{sec:bg-pipeline}\label{sec:bg-mixed}\label{sec:app-advantages}
BO repeatedly updates a predictive model and selects the next evaluation through an acquisition function \citep{garnett2023bayesian}. Expected improvement (EI) values possible reductions in the objective relative to the incumbent \citep{jones1998efficient}. Its usefulness depends on both the predictive distribution and how effectively it is optimized over the mixed space.

Search methods address different parts of this process. Trust regions restrict the candidate domain; acquisition ensembles combine several criteria; population-based optimizers search their trade-offs \citep{eriksson2019scalable,cowenrivers2022hebo,lyu2018mace,deb2002nsga2}. These choices can alter candidate effort, initialization and the observations subsequently available to the surrogate. 

Learned representations also shape the space an optimizer searches: examples include airfoil parameterizations and generative design models \citep{chen2020bezier,regenwetter2022generative_review}. Mixed-variable BO frameworks examine representation, surrogate and acquisition search together \citep{dreczkowski2023mcbo}. Our comparisons assess these choices jointly on engineering problems.

\subsection{TabPFN for Bayesian optimization}\label{sec:bg-pfn}
Prior-data fitted networks learn to predict from tabular contexts sampled from a pretraining distribution \citep{muller2022transformers,hollmann2024tabpfn}. At deployment, fixed weights condition predictions on the observed context. This provides an alternative to fitting GP kernel hyperparameters, but it does not remove the costs of inference or the choices involved in preprocessing and acquisition optimization.

These networks have been investigated for BO, constrained optimization and engineering prediction \citep{muller2023pfns4bo,yu2025constrained,picard2024untrained}. Prior constrained-engineering work already evaluates penalty-based optimization (PFN-Pen) and constraint-aware expected improvement (PFN-CEI and PFN-CEI+) \citep{yu2025constrained}. The present study examines ordered and nominal engineering choices and changes in the surrounding search under penalty-response scoring. Differentiable frozen predictors also support acquisition search, as explored in GIT-BO \citep{yu2026gitbo}. Our experiments evaluate 1 pretrained TabPFN model with fixed weights. 

\section{Method}
This section describes how we compare GP and TabPFN as surrogates in mixed-variable
BO. Following \citet{dreczkowski2023mcbo}, we separate each BO
configuration into a \textbf{surrogate} and a \textbf{search approach}, which comprises the
acquisition function, the acquisition optimizer and an optional trust region. We test
both surrogates under three search approaches on 33 benchmark problems and evaluate them
with three complementary metrics.

\subsection{Benchmark suite}
The suite contains 33 problems in four groups. The 21 synthetic benchmarks form two groups: 
\begin{enumerate}
    \item[(1)] 15 \textbf{ordinal synthetic benchmarks} from
\texttt{bbob-mixint} \citep{tusar2019mixint} and     \item[(2)] 6 \textbf{categorical synthetic benchmarks} from the mixed-variable BO literature \citep{zhang2020lvgp, ru2020cocabo, wan2021casmopolitan}.
\end{enumerate}
All synthetic problems have 2 to 10 variables. The other two groups are engineering design problems: 
\begin{enumerate}
    \item[(3)] The \textbf{ordinal engineering} group contains 8 engineering problems whose discrete variables are ordered, such as integer counts, gauges and catalog levels
\citep{gandomi2011firefly, kumar2020testsuite, yu2026bocode}. 
    \item[(4)] The \textbf{categorical
engineering} group contains 4 problems we invented by adding an unordered choice, such
as a material, cross-section or head type, to established design formulations. This suite of problems is one of the contributions of the paper.
\end{enumerate}

We keep ordinal and categorical problems apart because ordered levels carry distance information that unordered labels do not. The synthetic benchmarks separate behavior on engineering formulations from behavior on standard analytical test landscapes. The 12 engineering benchmarks are listed in Tables~\ref{tab:suite-opc} and~\ref{tab:suite-cpc}; full problem definitions are in Appendix~\ref{app:benchmarks}.

\subsection{BO configurations}
We define a BO configuration as a combination of a surrogate and a search approach to compare the complete BO configurations.

\paragraph{Surrogates.} We use two surrogates: the pretrained TabPFN-v3 \citep{grinsztajn2026tabpfn3} checkpoint
with fixed weights, and a GP
\citep{rasmussen2006gaussian}.

\paragraph{Search approaches.} We pair each surrogate with three search approaches
(Table~\ref{tab:search}). 
\begin{enumerate}%
    \item \textbf{Plain} search: scores Sobol sampled candidates over the full domain with expected improvement (EI). Both plain baselines use this acquisition objective: GP evaluates EI under its Gaussian posterior, while TabPFN integrates EI over its predictive bins. 
    \item \textbf{Trust-region (TR)} search:  scores Sobol sampled candidates inside an adaptive box around the incumbent \citep{eriksson2019scalable}. 
    \item \textbf{HEBO} search: optimizes the MACE acquisition ensemble with NSGA-II \citep{cowenrivers2022hebo}. 
\end{enumerate}

Within each search approach, we compare GP and TabPFN configurations. Preprocessing, variable handling and acquisition details also differ between configurations. The comparison field contains these six principal configurations and seven additional configurations selected retrospectively from existing runs to examine input warping, acquisition selection, candidate search and HEBO search effort. All 13 configurations enter the hierarchical model, attainment curves and ranks. Their implementation details are listed in Appendix~\ref{sec:frameworks}.

\begin{table}[h]
\centering
\caption{Search approaches. Each approach is evaluated with GP and TabPFN. EI: expected improvement; MACE: ensemble of EI, probability of improvement and
lower confidence bound.}
\label{tab:search}\label{tab:search-configurations}
\small
\begin{tabular}{@{}llll@{}}
\toprule
Search approach & Acquisition function & Acquisition optimizer & Effort per iteration 
\\
\midrule
Plain & EI   & Sobol pool, full domain & 2,000 candidates 
\\
TR    & EI   & Sobol pool, trust region & 2,000 candidates 
\\
HEBO  & MACE & NSGA-II & \shortstack[l]{Population 100;\\100 generations} 
\\
\bottomrule
\end{tabular}
\end{table}

\paragraph{Additional configurations.} We add GP with input warping, GP trust-region MACE with Sobol or NSGA-II candidate search, discrete-aware TabPFN MACE with Sobol or NSGA-II search, and reduced-search-budget HEBO variants for each surrogate. Table~\ref{tab:hp-arms} lists their names and settings. These comparisons concern complete configurations rather than isolated component effects.

\paragraph{Discrete variables.} Ordinal variables are treated as numerical and projected to the nearest valid level. In the principal plain and TR pairs, categorical variables are declared as nominal to TabPFN and passed as integer indices to the GP. HEBO-TabPFN receives numerical indices. Appendix~\ref{sec:fw-baselines} lists the treatment for every method.

\subsection{Evaluation protocol}\label{sec:app-target}
For each problem, we run 10 independent trials with distinct random seeds. Each trial
starts from 20 Sobol initial designs and runs 200 iterations, evaluating one design per
iteration. For each problem--seed pair, the configurations in this experiment use the same stored initial designs and responses. Below we detail three metrics for evaluations: target attainment, paired response, and average rank.

\paragraph{Target attainment.} We use attainment to compare reliability at a shared response-quality threshold within the fixed evaluation budget. Since the true optima are unknown, we measure progress
against empirical references \citep{more2009benchmarking}. Shared within-instance references express progress across engineering responses with different scales. Let $y^{A}_{bs}(t)$ be the best
response found by configuration $A$ on problem $b$ and seed $s$ after $t$ iterations. For
each problem--seed pair, $U_{bs}$ is the largest first-logged incumbent and $L_{bs}$ the lowest
final response among the principal plain, TR and HEBO GP/TabPFN configurations, which define the fixed empirical references (Appendix~\ref{app:rank-test-power}). These reference values are held fixed when the seven additional configurations enter the comparison field. The first log can include a post-initialization proposal. A run attains the target if it
closes 99\% of this gap:
\begin{equation}
  a^{A}_{bs}(t) =
  \begin{cases}
    1, & \text{if } \dfrac{y^{A}_{bs}(t)-L_{bs}}{U_{bs}-L_{bs}} \le \tau,\\[4pt]
    0, & \text{otherwise},
  \end{cases}
  \qquad \tau = 0.01 .
\end{equation}
The 1\% tolerance refers to this empirical response gap. The attainment rate $p^{A}(t)=\frac{1}{BS}\sum_{b=1}^{B}\sum_{s=1}^{S}a^{A}_{bs}(t)$
is the fraction of runs that reach the target, with every problem weighted equally. Repeated seeds describe variation within each problem; problem-level uncertainty reflects the limited observed suite. We
report final rates at iteration $T=200$ and estimate attainment-rate differences with a hierarchical Bayesian logistic model \citep{gelman2007multilevel}
(Appendix~\ref{app:model-spec}). Rates are expressed on the 0--1 scale; an attainment-rate difference of $0.10$ corresponds to 10 additional target-reaching runs per 100 at the fitted rates. These are absolute differences, not relative percentage changes. 

\paragraph{Paired response.} It uses the same recorded benchmark responses as attainment, including constraint penalties for engineering problems. It compares final responses without an attainment threshold and does not assess design feasibility. To compare final solution quality without a threshold, we
count wins, ties and losses between two configurations on the same problem and seed:
\begin{equation}
  D_\text{A-B} = \frac{1}{BS}\sum_{b=1}^{B}\sum_{s=1}^{S} w_{bs},
  \qquad
  w_{bs} =
  \begin{cases}
    +1, & \text{if } y^{A}_{bs}(T) < y^{B}_{bs}(T) \quad (A \text{ wins}),\\
    \phantom{+}0, & \text{if } y^{A}_{bs}(T) = y^{B}_{bs}(T) \quad (\text{tie}),\\
    -1, & \text{if } y^{A}_{bs}(T) > y^{B}_{bs}(T) \quad (A \text{ loses}).
  \end{cases}
\end{equation}
Positive $D_\text{A-B}$ favors $A$. Attainment and win--loss balance discard response magnitudes; normalized response gaps provide a complementary magnitude summary for the plain ordinal engineering comparison (Appendix~\ref{app:normalized-gap}). We obtain 95\% intervals with a Bayesian bootstrap over problems
\citep{rubin1981bayesianbootstrap} (Appendix~\ref{app:paired-sign}). If the interval lies entirely above or below zero, the interval supports a direction under this problem-reweighting analysis. Otherwise, we report the direction as unresolved. This checks sensitivity to the problem weights.

\paragraph{Average rank.} To place all configurations on one scale, we rank them by final
attainment rate within each problem and average the ranks across the problems of a group.

\section{Experiments and results}
We ask three questions: (1) whether TabPFN improves on GP under plain search, (2) whether that advantage persists within HEBO, and (3) how much changing the search approach improves either surrogate. We then place these comparisons within the full method field. Results use 200 sequential evaluations
after initialization and a target that closes 99\% (threshold $\tau$=1\%) of the shared empirical response gap. We report fitted attainment-rate differences between configurations, together with 95\% credible intervals. 

\subsection{Does TabPFN beat GP under plain search?}
TabPFN improves both target attainment and final responses on the ordinal engineering problems (Figure~\ref{fig:plain-revision}). It reaches the target in 43 of 80 runs (8 ordinal engineering problems $\times$ 10 seeds), compared with 25 for GP, giving a fitted attainment-rate difference of 0.224 [0.113,0.327]. The robustness checks are reported in Appendix~\ref{app:lomo}.

Comparing final responses directly also favors TabPFN. Across 80 paired runs on ordinal engineering problems, TabPFN achieves a lower final searched value in 50 runs, GP in 6, and 24 are tied. This gives $D_\text{TabPFN–GP}$=0.55: TabPFN’s win rate is 62.5\%, compared with 7.5\% for GP, with ties accounting for the remaining 30\%. The 95\% Bayesian-bootstrap interval for D is [0.28, 0.79], entirely above zero, supporting a TabPFN advantage on this suite without using a target threshold (Appendix~\ref{app:paired-sign}).

The other groups provide no clear attainment advantage under plain search. We observe no credible difference between the surrogates on the other three groups: each 95\% credible interval spans advantages for both GP and TabPFN. These groups contain different problems, so the contrast with ordinal engineering does not establish an effect of variable ordering.

\begin{figure}[!t]
\centering
\includegraphics[width=0.85\linewidth]{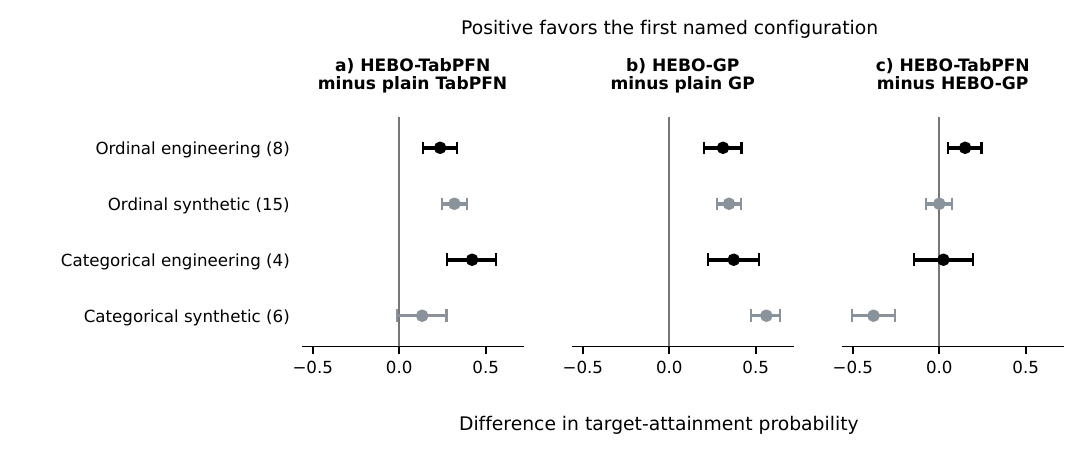}
\caption{Within-HEBO and HEBO-to-plain target-attainment differences from the selected 13-configuration model: fitted means and central 95\% credible intervals, with equal problem weighting. Positive favors the first named configuration. Comparisons use benchmark penalty responses and fixed within-group empirical targets.}
\label{fig:search-revision}
\end{figure}

\subsection{Does the advantage persist inside a stronger search (HEBO)?}
Within HEBO, TabPFN reaches the ordinal engineering target in 77.5\% of runs, compared with 62.5\% for GP, giving a fitted attainment-rate difference of 0.149 [0.052,0.245] (Figure~\ref{fig:search-revision}). This primary-target result is sensitive to target construction and problem composition; paired final responses do not establish the same advantage across problem-level uncertainty checks (Appendices~\ref{app:lomo} and~\ref{app:paired-sign}).

The within-HEBO comparison changes across the other groups. The categorical engineering attainment estimate favors TabPFN by an attainment-rate difference of 0.024, but the interval [-0.147, 0.194] includes zero. Ordinal synthetic benchmarks likewise leave the choice unresolved. Categorical synthetic benchmarks instead favor HEBO-GP by an attainment-rate difference of 0.380 [0.258, 0.507], and problem-reweighted paired final responses also favor GP, while paired-seed resampling remains unresolved. The choice of surrogate consequently depends on both the problem group and the outcome being measured.

\subsection{How much does the search approach matter?}
HEBO improves target attainment over plain search for both surrogates on the engineering problems. On ordinal engineering, the fitted attainment-rate gains are 0.237 [0.137, 0.333] for TabPFN and 0.311 [0.203, 0.418] for GP. On categorical engineering, they reach 0.422 [0.276, 0.562] and 0.373 [0.224, 0.520], respectively. Both categorical HEBO configurations also finish ahead of their plain counterparts in 38 of 40 paired runs. On categorical engineering, the evidence for improving the search configuration is clearer than the evidence for choosing one surrogate within HEBO.

The categorical penalty-response gains are concentrated: pressure head accounts for 10 of the 17 additional target successes achieved by HEBO-TabPFN over plain TabPFN. HEBO-TabPFN ties for first on pressure head and ranks first on welded material in the selected field, where conditional category-reference costs follow the label order. These are also the two problems with three categories, so this pattern cannot distinguish ordering from category count or problem identity (Appendix~\ref{app:latent-order}).

\begin{figure}[!t]
\centering
\begingroup
\makeatletter
\def\@captype{table}
\makeatother
\small
\caption{Observed final target attainment (\%) at 200 iterations and $\tau=1\%$: equal-problem means over 10 seeds per problem [95\% bootstrap confidence intervals]. Problems and then seeds are resampled, holding empirical targets fixed.}
\label{tab:raw-attainment}
\begin{tabular}{@{}lrrrr@{}}
\toprule
& \multicolumn{2}{c}{Ordinal} & \multicolumn{2}{c}{Categorical} \\
\cmidrule(lr){2-3}\cmidrule(l){4-5}
Configuration & Engineering (8) & Synthetic (15) & Engineering (4) & Synthetic (6) \\
\midrule
GP & \shortstack[r]{31.3\\{[11.3, 53.8]}} & \shortstack[r]{30.0\\{[11.3, 51.3]}} & \shortstack[r]{25.0\\{[0.0, 70.0]}} & \shortstack[r]{40.0\\{[6.7, 75.0]}} \\
TabPFN & \shortstack[r]{53.8\\{[26.3, 81.3]}} & \shortstack[r]{32.7\\{[14.7, 53.3]}} & \shortstack[r]{22.5\\{[0.0, 67.5]}} & \shortstack[r]{45.0\\{[15.0, 76.7]}} \\
HEBO-GP & \shortstack[r]{62.5\\{[35.0, 87.5]}} & \shortstack[r]{64.7\\{[44.7, 83.3]}} & \shortstack[r]{62.5\\{[35.0, 90.0]}} & \shortstack[r]{96.7\\{[86.7, 100.0]}} \\
HEBO-TabPFN & \shortstack[r]{77.5\\{[51.3, 96.3]}} & \shortstack[r]{64.7\\{[44.7, 83.3]}} & \shortstack[r]{65.0\\{[30.0, 97.5]}} & \shortstack[r]{58.3\\{[43.3, 73.3]}} \\
\bottomrule
\end{tabular}
\endgroup
\vspace{0.6em}
\includegraphics[width=0.78\linewidth]{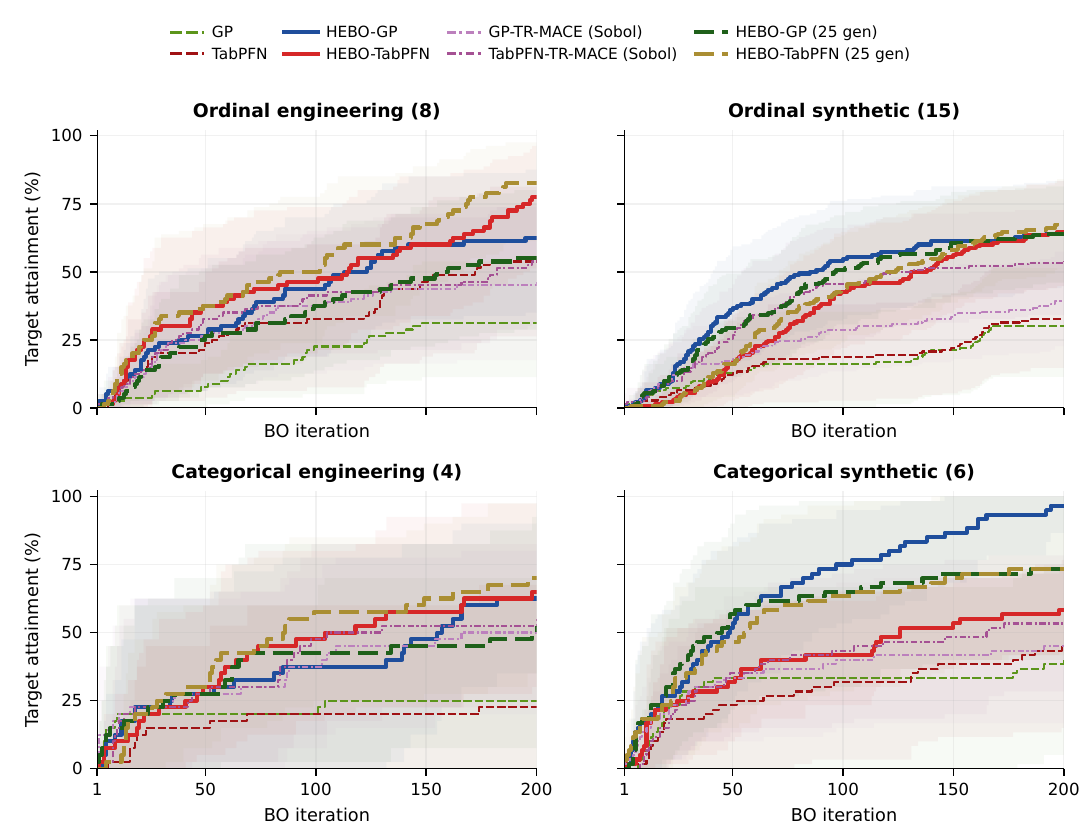}
\caption{Target attainment in the selected 13-configuration field at $\tau=1\%$; higher is better. Curves weight problems equally, using 10 seeds each and fixed problem--seed targets shared by all configurations. Shading: pointwise 95\% bootstrap intervals, resampling problems then complete seed trajectories (Appendix~\ref{app:attainment-bands}). Eight of the thirteen configurations are drawn; Figure~\ref{fig:success-fullfield} gives the full field, the omissions and the colour and dash conventions.}
\label{fig:success-restored}
\end{figure}

HEBO also improves both surrogates on ordinal synthetic benchmarks, by attainment-rate gains of 0.319 [0.246,0.392] for TabPFN and 0.346 [0.276,0.414] for GP. On categorical synthetic benchmarks, raw attainment rises from 45.0\% to 58.3\% for TabPFN and from 40.0\% to 96.7\% for GP (Table~\ref{tab:raw-attainment}). The fitted attainment-rate gain is positive for GP, 0.562 [0.472,0.641], but unresolved for TabPFN, 0.133 [-0.013,0.274]. These gains reflect the complete HEBO configuration, which changes acquisition, candidate search, and computational effort together. The separate equal-candidate confinement experiment provides less decisive evidence: its attainment intervals include zero for both surrogates (Appendix~\ref{app:confinement-campaign}). Thus, the observed HEBO gains cannot be attributed simply to restricting the search region.

\subsection{Where do configurations sit in the full field?}
Within the selected 13-configuration field, HEBO-TabPFN (25 gen) has the best average attainment rank on ordinal engineering and HEBO-GP (25 gen) leads on ordinal synthetic benchmarks; HEBO-GP leads both categorical groups (Appendix~\ref{app:headline-comparisons}, Figure~\ref{fig:rank-matched}); that appendix notes a variable-treatment difference that bears on the categorical reversal. Among the principal plain and HEBO configurations, the highest observed attainment is 77.5\% on ordinal engineering and 65.0\% on categorical engineering (Table~\ref{tab:raw-attainment}). Even these configurations leave a substantial share of runs short of the target. Ranks average within-problem positions and need not follow the ordering of overall attainment rates.

\begin{figure}[!htbp]
\centering
\includegraphics[width=\linewidth]{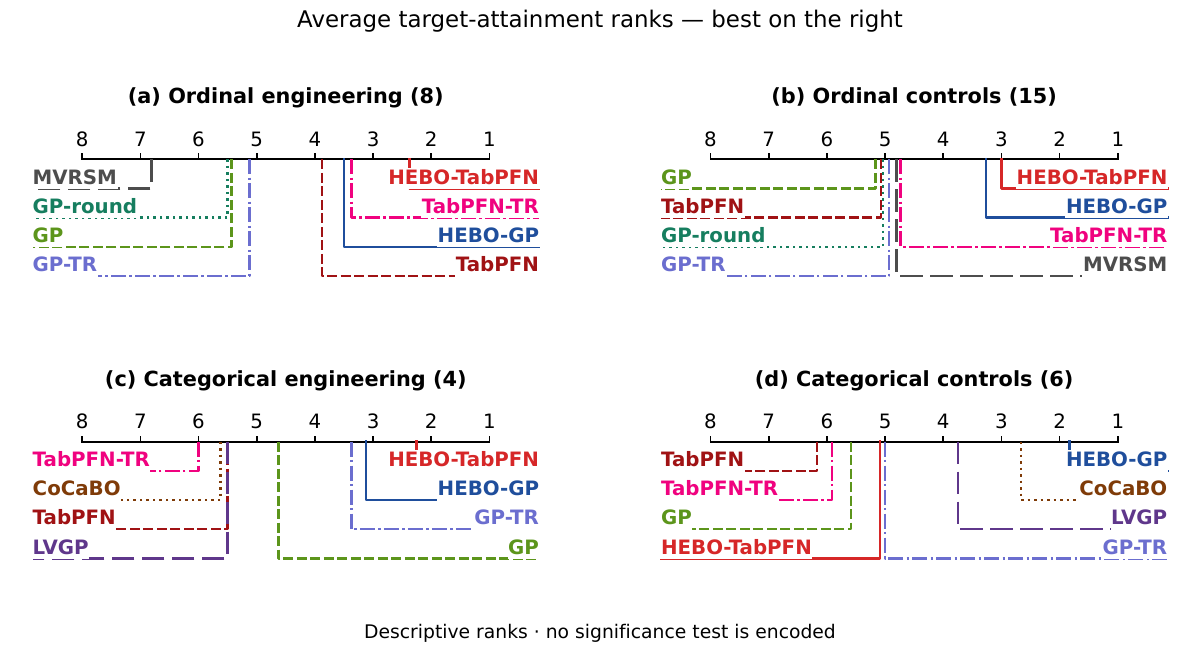}
\caption{Average final-attainment ranks within the fixed eight-method rosters shown; rank 1 is best (right). Connectors show mean ranks, with ties averaged and problems weighted equally. This descriptive comparison uses earlier complete-coverage corpus targets, on the same 33 problems as the rest of the paper (Ackley-53d excluded); Figure~\ref{fig:success-restored} instead uses six-reference targets. The rosters differ by design; Figure~\ref{fig:rank-matched} ranks the 13-configuration field. No significance test is encoded.}
\label{fig:rank-wider}
\end{figure}

The additional configurations examine input warping, acquisition selection, candidate search and HEBO search effort. Appendix~\ref{app:component-ladder} reports their target-attainment contrasts alongside paired final responses. These comparisons concern complete implementations rather than isolated component effects. A separate descriptive comparison includes GP-round and MVRSM on ordinal problems and CoCaBO and LVGP on categorical problems, using the earlier corpus-based targets (Figure~\ref{fig:rank-wider}).

\section{Discussion and conclusion}\label{sec:discussion}
\paragraph{When TabPFN helps.}\label{sec:disc-synthesis}\label{sec:disc-implications}
The ordinal engineering results indicate that TabPFN should be tested alongside GP in the chosen engineering search approach. Ordered catalogs and counts often appear in problems like those discussed here \citep{golinski1973speed_reducer,sandgren1990pressure_vessel,mathern2021structural}.

\paragraph{Search approach matters.}
For categorical engineering, the HEBO configurations improve native penalty-response attainment and final responses over their plain counterparts, while the within-HEBO surrogate preference remains unresolved. These results support comparing complete configurations, including their encoding choices. The cost of generating proposals should be weighed against the cost of evaluating objectives in the intended application. Appendix~\ref{app:walltime} lists the measured deployment times.

\paragraph{Limitations.}\label{sec:disc-limitations}
This study evaluates one pretrained TabPFN model on an analytical suite, using only four categorical engineering constructions and different problem identities for the ordinal and categorical groups. As a result, the group pattern does not isolate the effect of variable ordering. To test transfer beyond this suite, independent design families and simulator-based applications are needed. The outcomes measure native penalty responses. Pressure head illustrates a bottleneck in translating response improvements into engineering performance: lower penalty responses and target attainment need not imply constraint satisfaction. Establishing feasible design quality requires a separate analysis of evaluated designs and constraint residuals, which lies outside the outcomes studied here \citep{yu2025constrained}. These analytical results do not confirm reliability in a physical system.

\paragraph{Practical guidance.}\label{sec:disc-rec}
This protocol can be applied to other surrogates and search approaches by fixing the design space, budget, and reference construction, then reporting attainment, paired final responses, and problem-level uncertainty. Use the same valid initial designs for paired configurations, keep complete records of design and constraint histories, and check how results change with different references, seeds, and problem setups. BOCoDe provides a way to connect engineering formulations to a common BO interface \citep{yu2026bocode}. Related design variants should remain within the same development or test family. Using repeated seeds helps refine evidence for existing problems, while independent families are needed to test transfer \citep{demsar2006statistical}.

\label{sec:disc-impact}

\paragraph{Conclusion.}\label{sec:conclusions}
Plain TabPFN improves attainment and paired final response on the tested ordinal engineering suite. Within HEBO, its attainment advantage is positive at the primary target but sensitive to target tolerance, reference composition and problem composition. For categorical engineering, HEBO improves both surrogate configurations over plain search, while their within-HEBO comparison remains unresolved. We recommend that mixed-variable BO evaluations report shared-target attainment, paired final responses, problem-level uncertainty, and direct feasibility evidence. This will help assess configuration choices for the intended engineering application.

\section*{Data and code availability}
The benchmark definitions, optimizer configurations, analysis code and the scripts that regenerate the figures and the main 13-configuration results are available at \url{https://github.com/chrishat310/order-or-not}. The separate confinement campaign, the numerical reference searches and the timing records are not included. LVGP and CoCaBO, which appear only in the wider-field comparison, are not redistributed there; their implementations are available from the original authors at \url{https://github.com/syerramilli/lvgp-bayes} and \url{https://github.com/rubinxin/CoCaBO_code}. The derived run records used in this paper (final responses, empirical targets, per-iteration running minima and fitted contrasts) are archived on Zenodo at \url{https://doi.org/10.5281/zenodo.25541829}. The appendix documents the tested optimizer configurations and statistical procedures.

\section*{Acknowledgements}
This work was completed as part of the first author's Master's thesis at ETH Zurich, carried out at the Massachusetts Institute of Technology. We thank Mark Fuge for supervising the thesis at ETH Zurich.

\FloatBarrier

\bibliographystyle{tmlr}
\bibliography{references-cited-only}
\newpage
\FloatBarrier
\appendix
\newpage
\startcontents[appendices]
\phantomsection
\section*{Table of Contents for Appendices}
\printcontents[appendices]{}{1}{}

\newpage
\section{Robustness and supporting results}\label{app:robustness}\label{sec:res-versions}

\subsection{Reference, pairing and prior sensitivity}\label{app:lomo}\label{sec:s3-lomo}

\paragraph{Primary contrasts and robustness.}
The plain ordinal-engineering comparison gives 43 target hits for TabPFN and 25 for GP out of 80 runs, with a fitted attainment-rate difference of 0.224 [0.113,0.327]. Its central 95\% credible interval remains positive across the five tested target tolerances, the prior grid and each single omission from the target-defining configurations. Comparing the best recorded benchmark response at the end of the budget, including the implemented penalties and clipping, gives 50 TabPFN wins, 6 GP wins and 24 ties (Appendix~\ref{app:paired-sign}).
Within HEBO, TabPFN reaches the ordinal engineering target in 77.5\% of runs, compared with 62.5\% for GP, giving a fitted attainment-rate difference of 0.149 [0.052,0.245] (Figure~\ref{fig:search-revision}). This result is less consistent across evaluation criteria than the plain-search result. Paired final responses favor TabPFN on average, but their interval includes zero when problem weights or problem composition vary (Appendix~\ref{app:paired-sign}, Table~\ref{tab:uniform-paired-main}). The attainment advantage also becomes unresolved at the loosest tested tolerance of 5\%, under resampling of problem composition, and when HEBO-TabPFN is omitted from target construction. HEBO-TabPFN therefore reaches the primary target more reliably on this suite, with sensitivity to target construction and problem composition.

We omit each of the 6 ordinal-engineering reference configurations in turn when reconstructing $f_L$ and $f_0$ for every problem--seed instance. The target tolerance remains at $\tau=1\%$, and all 13 likelihood configurations and their observed runs remain in the statistical model, including the configuration omitted from reference construction. Five omissions change run-level attainment indicators and produce 5 distinct Binomial count designs, each fitted separately. Omitting GP leaves all success counts unchanged and reuses the baseline posterior. All 6 checks retain a positive plain ordinal credible interval. The within-HEBO interval spans 0 when HEBO-TabPFN is omitted and is positive in the other 5 checks. This tests single-configuration reference influence rather than jointly changing the reference and likelihood fields.

Table~\ref{tab:current-target-tolerance} varies tolerance with fixed references, likelihood fields and default priors. Plain ordinal direction remains positive at all 5 tolerances; within-HEBO ordinal uncertainty spans 0 at 5\%.

\begin{table}[htbp]
\centering\footnotesize
\setlength{\tabcolsep}{4pt}
\caption{TabPFN--GP attainment contrasts across target tolerances, retaining fixed references, default priors and retained likelihood fields. Columns compare the named search configurations. Entries are fitted means and central 95\% credible intervals; positive favors TabPFN. The primary tolerance is 1\%.}
\label{tab:current-target-tolerance}
\begin{tabular}{@{}rrrr@{}}
\toprule
$\tau$ & Ordinal, plain & Ordinal, HEBO & Categorical, HEBO\\
\midrule
0.1\% & $+0.124\;[+0.058,+0.193]$& $+0.237\;[+0.139,+0.332]$& $+0.125\;[-0.048,+0.295]$\\
0.5\% & $+0.224\;[+0.120,+0.325]$& $+0.174\;[+0.076,+0.272]$& $+0.125\;[-0.042,+0.293]$\\
1\% & $+0.224\;[+0.113,+0.327]$& $+0.149\;[+0.052,+0.245]$& $+0.024\;[-0.147,+0.194]$\\
2\% & $+0.149\;[+0.058,+0.239]$& $+0.126\;[+0.032,+0.219]$& $-0.075\;[-0.242,+0.096]$\\
5\% & $+0.186\;[+0.095,+0.276]$& $+0.026\;[-0.060,+0.112]$& $+0.002\;[-0.140,+0.139]$\\
\bottomrule
\end{tabular}
\end{table}

\paragraph{Paired attainment.}\label{app:paired-attainment}
On fixed targets, let $I_{acs}$ be attainment and $d_{cs}=I_{Acs}-I_{Bcs}$. The empirical contrast averages $d_{cs}$ over seeds within problems, then equally over problems. We resample 10 complete paired seed blocks within each fixed problem; 50,000 draws give percentile 95\% intervals \citep{efron1979bootstrap}. These are empirical resampling intervals, not hierarchical credible intervals. With 10 seeds, saturated blocks can have no bootstrap variation despite uncertainty in the underlying probabilities.

Across the 80 ordinal-engineering problem--seed pairs (8 problems $\times$ 10 seeds), both surrogates reach the target in 25 pairs, TabPFN alone in 18, GP alone in 0, and neither in 37. Every one of the 18 discordant pairs favors TabPFN, which is what produces the $+0.2250$ empirical mean in Table~\ref{tab:paired-attainment}. Both resampling scopes preserve the positive direction. Within HEBO, resampling observed problem composition leaves the direction unresolved (Table~\ref{tab:paired-attainment}).

\begin{table}[htbp]
\centering\footnotesize
\caption{Paired target-attainment sensitivities with fixed targets. Positive favors TabPFN. Means weight problems equally; percentile 95\% intervals resample paired seeds within fixed problems, or observed problem slots followed by paired seeds. Bold marks the one comparison whose interval excludes zero under both resampling scopes.}
\label{tab:paired-attainment}
\begin{tabular}{@{}p{5.6cm}rrr@{}}
\toprule
Comparison & Empirical mean & Fixed suite & Problems then seeds\\
\midrule
 \textbf{Ordinal engineering, plain TabPFN--GP}& $\mathbf{+0.2250}$ & $\mathbf{[+0.1500,+0.3000]}$ & $\mathbf{[+0.0625,+0.4125]}$\\
 Ordinal synthetic, plain TabPFN--GP& $+0.0267$ & $[-0.0200,+0.0733]$ & $[-0.0467,+0.0933]$\\
 Categorical engineering, plain TabPFN--GP& $-0.0250$ & $[-0.0750,0.0000]$ & $[-0.1000,0.0000]$\\
 Categorical synthetic, plain TabPFN--GP& $+0.0500$& $[-0.0500,+0.1500]$& $[-0.0667,+0.1833]$\\
 Ordinal engineering, HEBO TabPFN--GP& $+0.1500$ & $[+0.0625,+0.2375]$ & $[-0.2250,+0.5125]$\\
 Categorical engineering, HEBO TabPFN--GP& $+0.0250$ & $[-0.1500,+0.2250]$ & $[-0.4000,+0.4500]$\\
\bottomrule
\end{tabular}
\end{table}

\paragraph{Prior scales.}\label{app:prior-sensitivity}
With the primary target and response fields fixed, configuration-effect Normal standard deviations $s_\alpha\in\{2.5,5,10\}$ cross shared random-effect HalfNormal scales $s_\sigma\in\{0.75,1.5,3\}$, giving 9 settings for each engineering group \citep{gelman2007multilevel}. The default $(5,1.5)$ reuses its baseline fit; synthetic benchmarks use the default and the tight $(2.5,0.75)$ and broad $(10,3)$ corners. Fits use 4 NUTS chains with target acceptance 0.95 and 1,500 warmup/1,500 retained iterations per chain. All have maximum rank/folded $\hat R<1.01$, no divergences or depth saturation.

All retained prior settings preserve positive plain and within-HEBO ordinal contrasts; categorical engineering contrasts remain unresolved. Table~\ref{tab:current-prior-sensitivity} summarizes variation across fits rather than pooling them into a single interval.

\begin{table}[htbp]
\centering\footnotesize
\setlength{\tabcolsep}{4pt}
\caption{Prior sensitivity at the primary target, with fixed responses and references. Ranges span separate fits, not a pooled interval. Engineering contrasts cover 9 prior settings; synthetic benchmarks cover the default and 2 corners. Direction follows each setting's central 95\% interval.}
\label{tab:current-prior-sensitivity}
\begin{tabular}{@{}p{5.4cm}rrr@{}}
\toprule
Comparison & Mean range & Lower-endpoint range & Direction\\
\midrule
Ordinal engineering, plain & $[+0.220,+0.225]$& $[+0.111,+0.116]$& positive\\
Ordinal engineering, HEBO & $[+0.147,+0.151]$& $[+0.050,+0.055]$& positive\\
Categorical engineering, plain & $[-0.026,-0.024]$ & $[-0.143,-0.133]$& unresolved\\
Categorical engineering, HEBO & $[+0.023,+0.026]$& $[-0.156,-0.145]$& unresolved\\
Ordinal synthetic, plain & $[+0.026,+0.026]$& $[-0.044,-0.040]$& unresolved\\
Categorical synthetic, plain & $[+0.049,+0.050]$& $[-0.069,-0.064]$& unresolved\\
Categorical synthetic, HEBO & $[-0.383,-0.373]$& $[-0.507,-0.501]$& negative\\
\bottomrule
\end{tabular}
\end{table}

\subsection{Supplementary confinement comparison on ordinal engineering}\label{app:confinement-campaign}\label{app:common-count}
This supplementary analysis supports the main-text discussion of search configurations. It is reported separately because it uses an ordinal engineering campaign with its own fixed response references; it does not support categorical conclusions. The campaign compares GP and TabPFN, each with unrestricted or adaptive trust-region search, using 10 seeds on 8 problems and 2,000 candidates per iteration. Let $G_a=\bar p_{a,\mathrm{TR}}-\bar p_{a,\mathrm{full}}$ be surrogate $a$'s fitted attainment gain and $\Delta_G=G_{\mathrm{TabPFN}}-G_{\mathrm{GP}}$ their double difference.

\begin{table}[htbp]
\centering\footnotesize
\caption{Primary target-attainment contrasts within the supplementary confinement campaign. Entries are fitted means and central 95\% credible intervals. Positive favors confinement for the first 2 rows and a larger TabPFN confinement gain for the last.}
\label{tab:confinement-target}
\begin{tabular}{@{}lrr@{}}
\toprule
Comparison & Mean & Central 95\% interval\\
\midrule
TabPFN, confined--unrestricted & \pConfPFNMean{} & \pConfPFNCI{}\\
GP, confined--unrestricted & \pConfGPMean{} & \pConfGPCI{}\\
TabPFN--GP confinement-gain difference & \pConfGainDiffMean{} & \pConfGainDiffCI{}\\
\bottomrule
\end{tabular}
\end{table}

Primary attainment gains and their difference remain unresolved, as do paired-attainment checks under both resampling scopes. Paired final response favors GP confinement under problem reweighting and fixed-suite seed resampling, but becomes unresolved when problems and seeds both vary. Table~\ref{tab:uniform-paired-confinement} reports the 2 win--loss gains and their difference; the latter subtracts GP's gain from TabPFN's within each complete 4-configuration block and ranges over $[-2,2]$.

\begin{table}[htbp]
\centering\footnotesize
\setlength{\tabcolsep}{3pt}
\caption{Paired final-response summaries for the separate confinement campaign, using complete 4-configuration blocks. Positive favors confinement for the first 2 rows; the last is the TabPFN-minus-GP difference in win--loss gains. Interval definitions match Table~\ref{tab:uniform-paired-main}.}
\label{tab:uniform-paired-confinement}
\begin{tabular}{@{}p{4.5cm}rrrr@{}}
\toprule
Comparison & Mean & \shortstack{Problem\\reweighting} & \shortstack{Fixed-suite\\paired seeds} & \shortstack{Problems then\\paired seeds}\\
\midrule
TabPFN, confined--unrestricted & $+0.125$ & $[-0.173,+0.455]$ & $[-0.050,+0.300]$ & $[-0.250,+0.500]$\\
GP, confined--unrestricted & $+0.338$ & $[+0.007,+0.672]$ & $[+0.175,+0.500]$ & $[-0.062,+0.725]$\\
TabPFN--GP difference in confinement sign gains & $-0.212$ & $[-0.653,+0.229]$ & $[-0.438,+0.013]$ & $[-0.725,+0.287]$\\
\bottomrule
\end{tabular}
\end{table}

Unlike the main experiment, this separate campaign does not share initial designs across configurations. Equal counts control candidate effort, while initial-design projection and numerical preprocessing differ; GP also changes from Gaussian EI to $q$-log-EI. Source checks show different initial designs, and complete logged initial coordinates are unavailable. These are configuration comparisons, not isolated confinement effects. A matched comparison requires identical stored valid initial designs and the same preprocessing and acquisition within each surrogate pair.

\FloatBarrier
\Needspace{22\baselineskip}
\subsection{Per-problem improvement magnitude}\label{app:normalized-gap}
Table~\ref{tab:penalty-gap-by-problem} uses the fixed normalized response gap defined in Appendix~\ref{app:full-method-metrics}. All 160 runs have finite values and positive denominators; means average 10 seeds per problem and weight the 8 problems equally. Because this metric is an absolute response difference rather than a rank, equal weighting bounds each problem's influence but not its scale. The mean GP-minus-TabPFN gap is 0.08378. Pressure vessel supplies 46.9\% of the summed differences and stepped cantilever 19.8\%; removing pressure vessel reduces the mean to 0.05084. These magnitudes complement the attainment and win--loss summaries.

\begin{table}[H]
\centering
\caption{Final normalized response gaps for the plain ordinal pair, averaged over 10 seeds per problem. Lower is better; positive GP-minus-TabPFN differences favor TabPFN. Fixed empirical references define the scale; these gaps do not certify feasibility.}
\label{tab:penalty-gap-by-problem}
\footnotesize
\begin{tabular}{@{}lrrr@{}}
\toprule
Problem & GP & TabPFN & GP minus TabPFN \\
\midrule
Stepped cantilever & 0.22273 & 0.09011 & $+0.13262$\\
Multiple-disc clutch brake & 0.01580 & 0.00000 & $+0.01580$\\
Compression spring & 0.14521 & 0.00576 & $+0.13945$\\
Euler--Bernoulli beam & 0.01317& 0.01270& $+0.00046$\\
Pressure vessel & 0.38184& 0.06750& $+0.31434$\\
Reinforced concrete beam & 0.01990 & 0.00590 & $+0.01399$\\
Speed reducer & 0.01322 & 0.00886 & $+0.00437$\\
Welded beam (mixed) & 0.37983 & 0.33064 & $+0.04919$\\
\midrule
Equal-problem mean & 0.14896& 0.06518& $+0.08378$\\
\bottomrule
\end{tabular}
\end{table}
\FloatBarrier
\subsection{Problem-level convergence}\label{app:problem-convergence}
\begin{figure}[H]
\centering
\includegraphics[width=\linewidth]{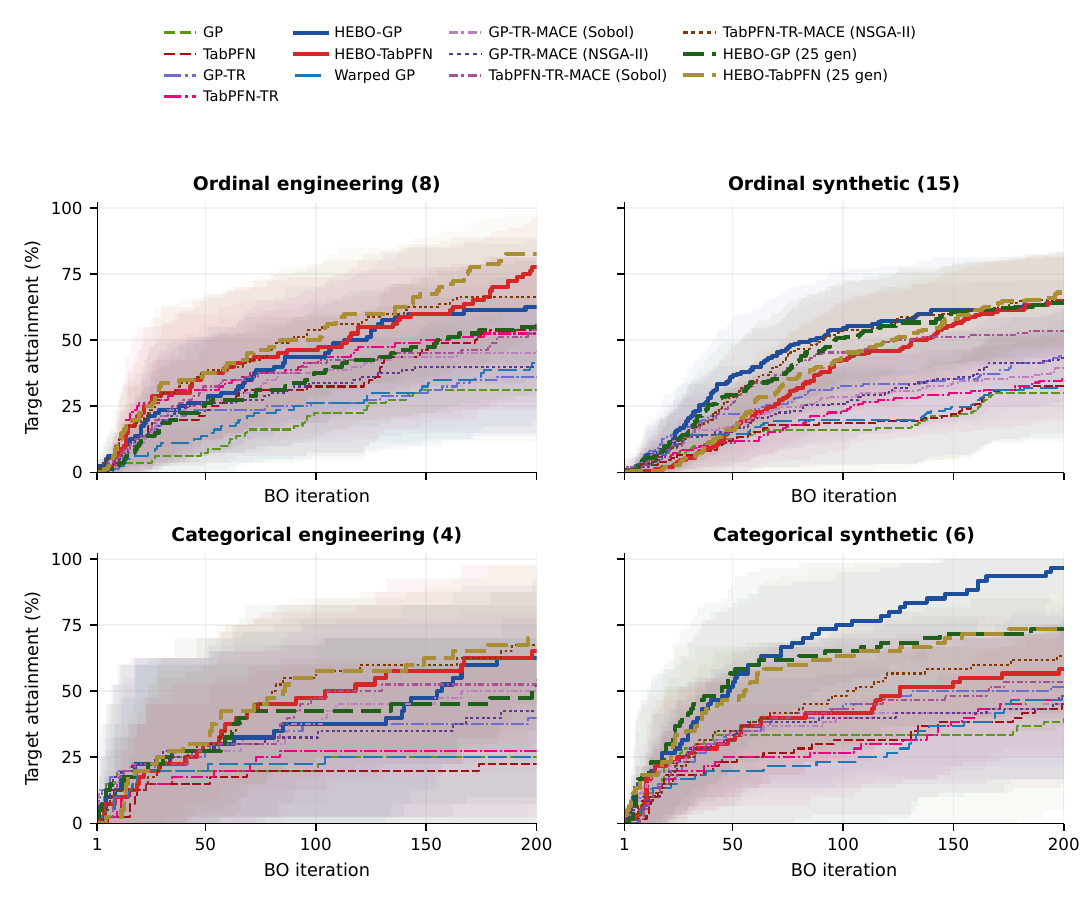}
\caption{Target attainment for the full 13-configuration field, at $\tau=1\%$; higher is better. This is Figure~\ref{fig:success-restored} with the five configurations omitted there restored: GP-TR, TabPFN-TR, GP-TR-MACE (NSGA-II), TabPFN-TR-MACE (NSGA-II) and Warped GP. Curves, targets, weighting and bootstrap bands are identical; only the drawn configurations differ. Throughout the paper a configuration keeps one colour, cool for the GP family and warm for TabPFN, and shares its dash with its opposite-family twin: HEBO solid, budget dashed.}
\label{fig:success-fullfield}
\end{figure}

\begin{figure}[H]
\centering
\includegraphics[width=\linewidth,height=0.69\textheight,keepaspectratio]{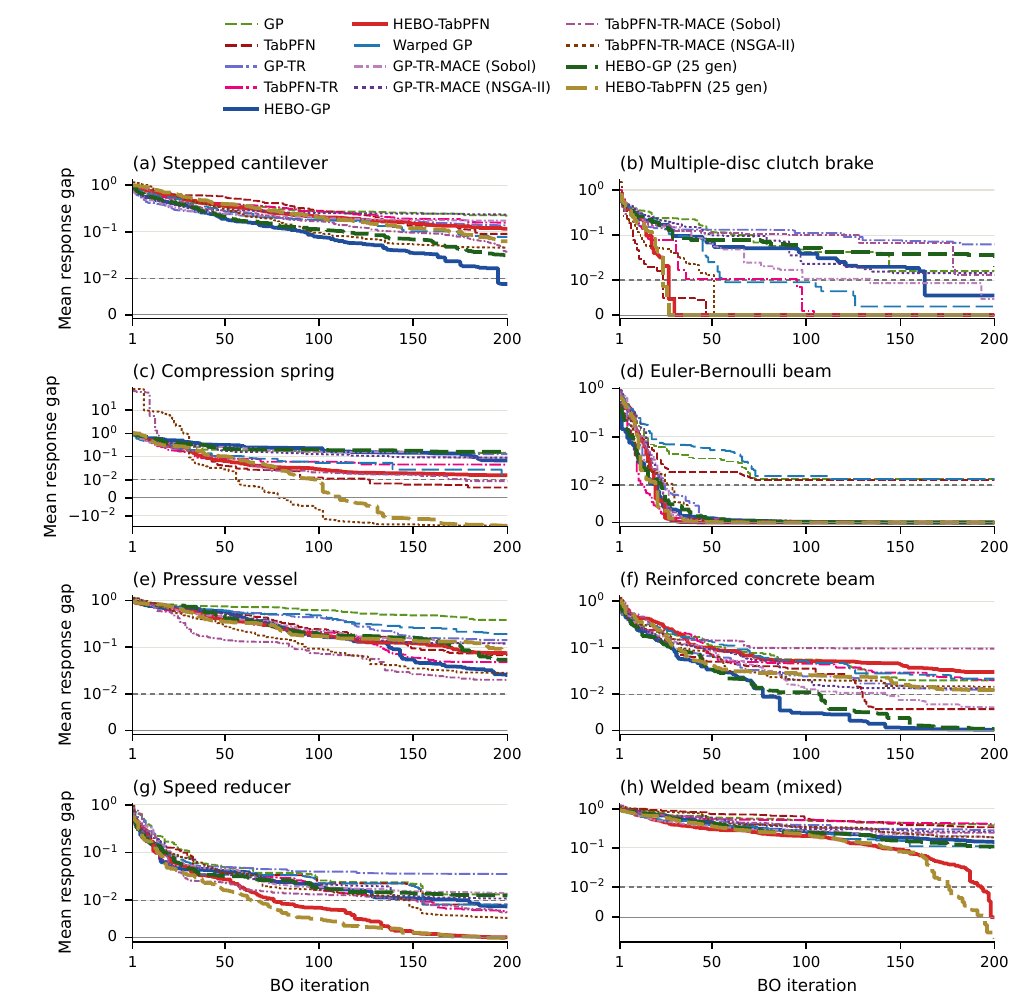}
\caption{Problem-level convergence on the 8 ordinal engineering problems. Curves are 10-seed mean normalized response gaps; lower is better. Plotting conventions and reference construction are specified in Appendix~\ref{app:rank-test-power}.}
\label{fig:convergence-ordinal-engineering}
\end{figure}

\begin{figure}[H]
\centering
\includegraphics[width=\linewidth,height=0.79\textheight,keepaspectratio]{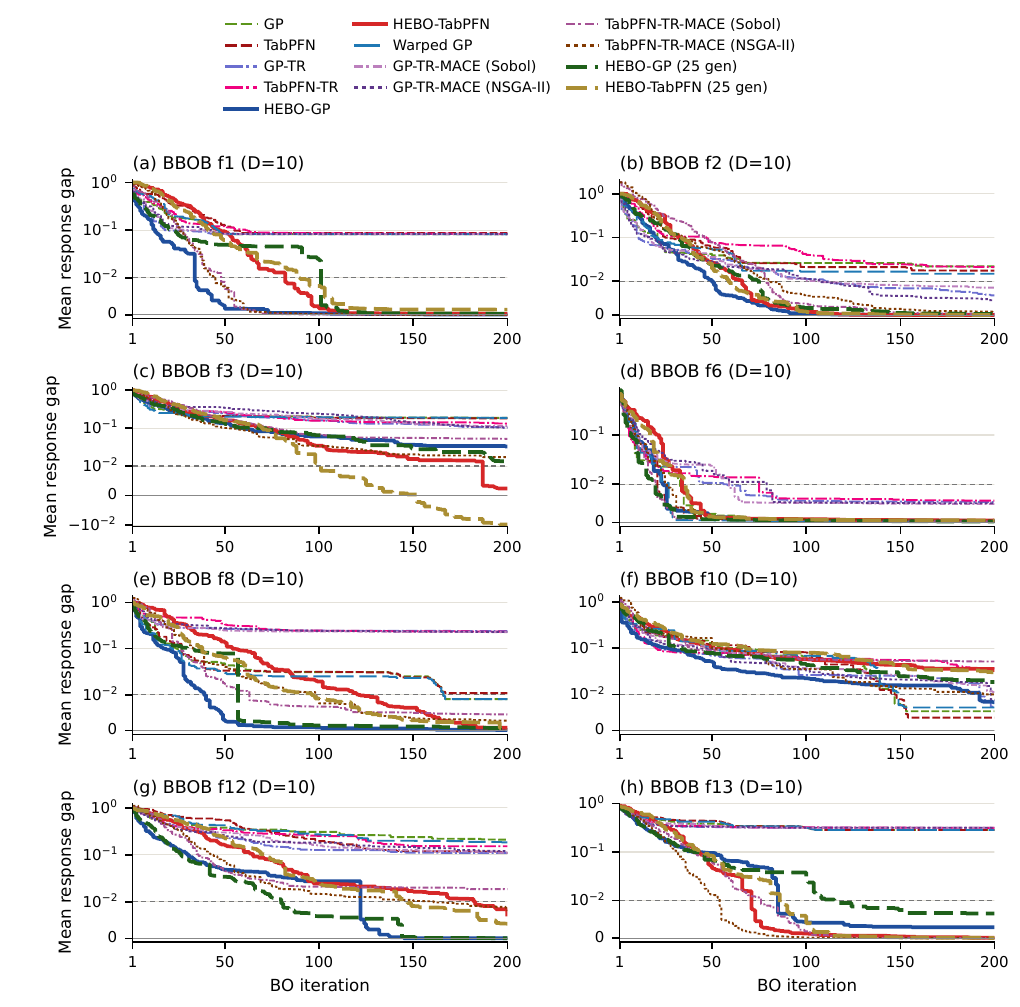}
\caption{Problem-level convergence on the first 8 of 15 ordinal synthetic benchmarks, using the same normalization and display conventions as Figure~\ref{fig:convergence-ordinal-engineering}.}
\label{fig:convergence-ordinal-controls-a}
\end{figure}

\begin{figure}[H]
\centering
\includegraphics[width=\linewidth,height=0.79\textheight,keepaspectratio]{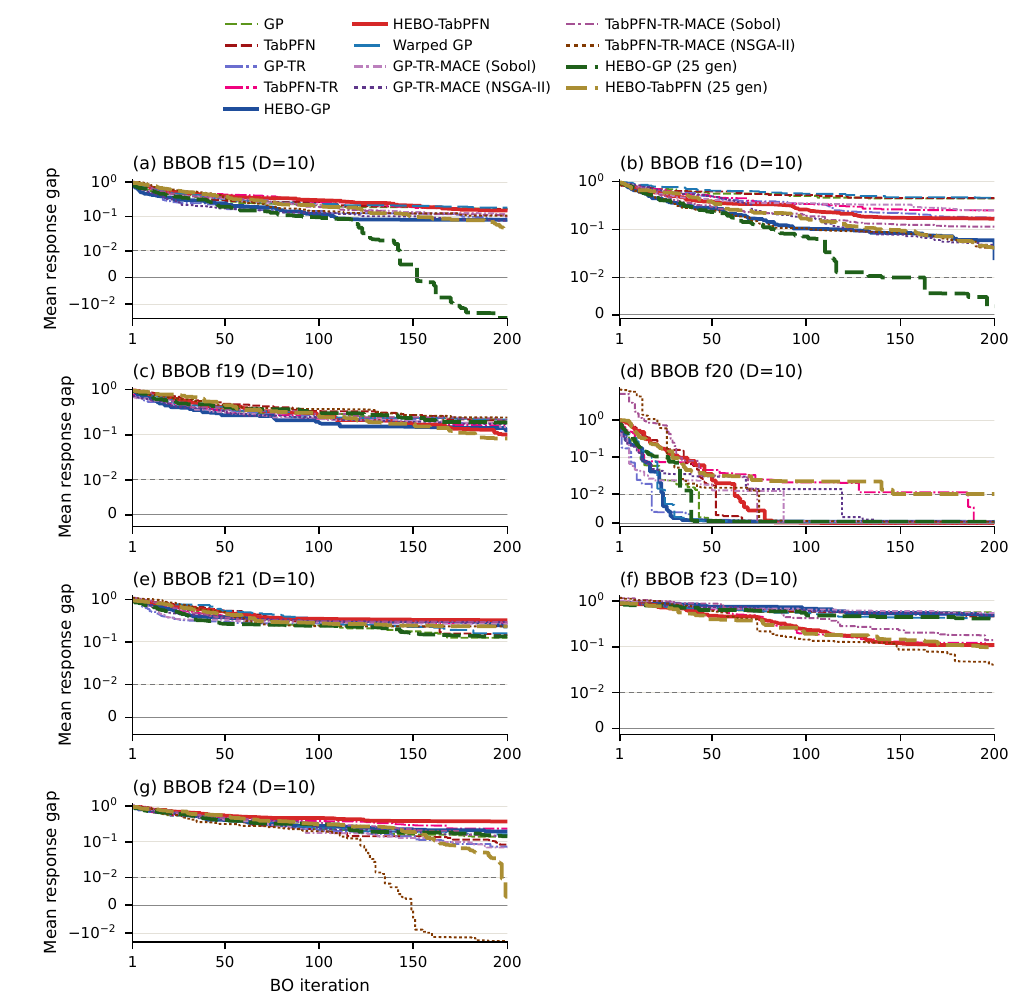}
\caption{Problem-level convergence on the remaining 7 ordinal synthetic benchmarks, using the same normalization and display conventions as Figure~\ref{fig:convergence-ordinal-engineering}.}
\label{fig:convergence-ordinal-controls-b}
\end{figure}

\begin{figure}[H]
\centering
\includegraphics[width=\linewidth,height=0.79\textheight,keepaspectratio]{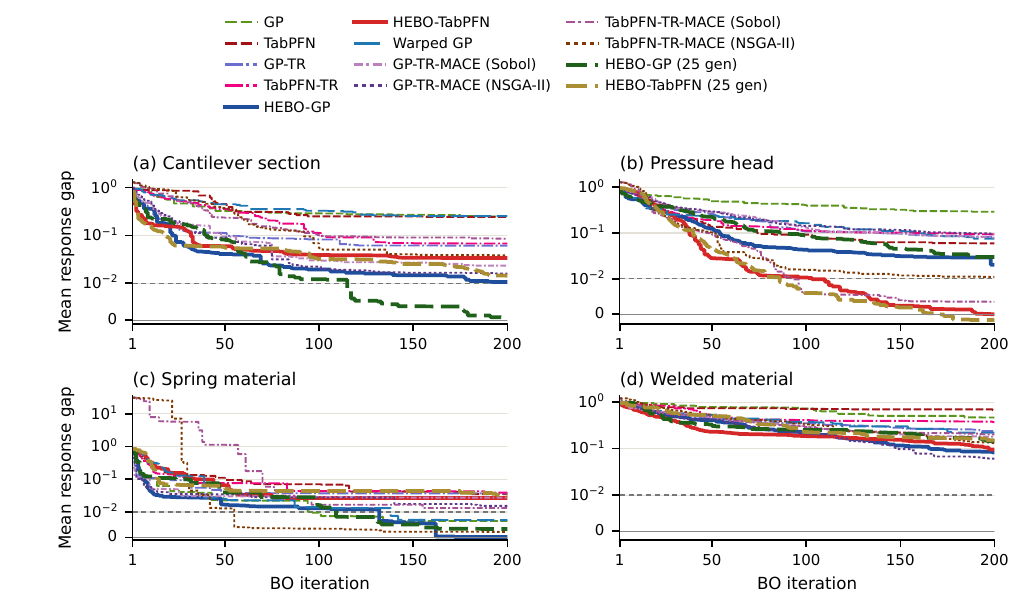}
\caption{Problem-level convergence on the 4 categorical engineering problems, using the same normalization and display conventions as Figure~\ref{fig:convergence-ordinal-engineering}.}
\label{fig:convergence-categorical-engineering}
\end{figure}

\begin{figure}[H]
\centering
\includegraphics[width=\linewidth,height=0.79\textheight,keepaspectratio]{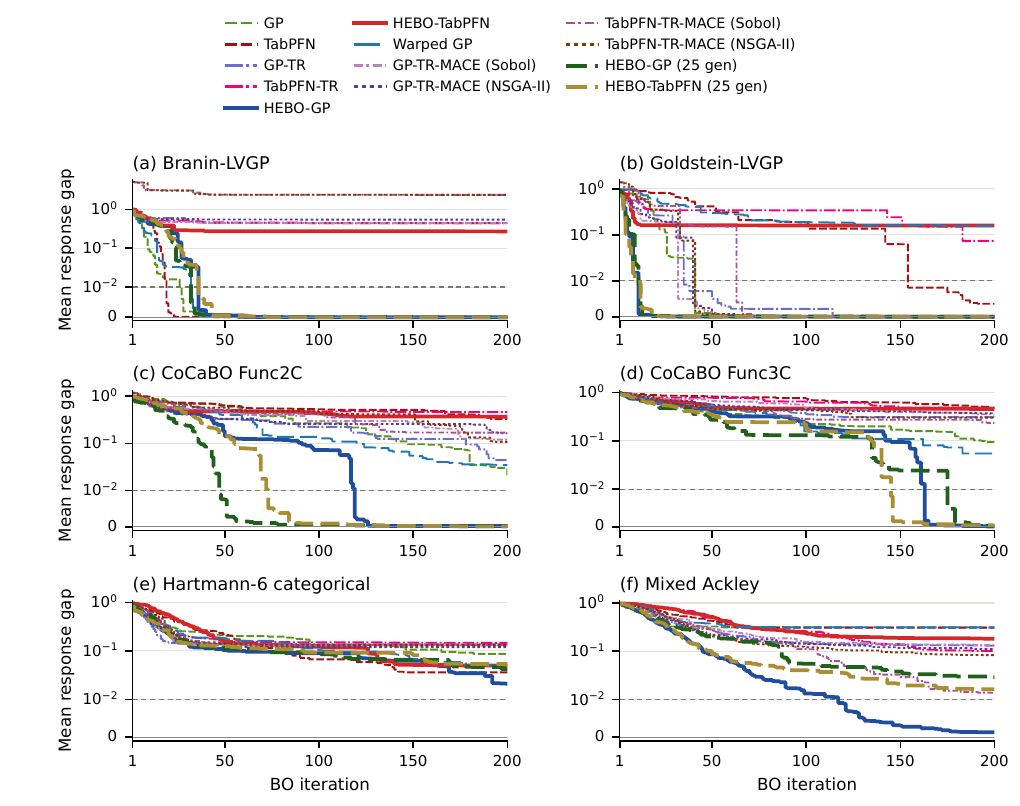}
\caption{Problem-level convergence on the 6 categorical synthetic benchmarks, using the same normalization and display conventions as Figure~\ref{fig:convergence-ordinal-engineering}.}
\label{fig:convergence-categorical-controls}
\end{figure}

Figures~\ref{fig:convergence-ordinal-engineering}--\ref{fig:convergence-categorical-controls} show convergence on all 33 problems for the 13-configuration field. Each curve averages the normalized running-minimum benchmark response over 10 seeds, using the same fixed references as the attainment analysis. Lower is better. Each panel uses its own symmetric-logarithmic vertical scale, with a linear region between $-0.01$ and $+0.01$. Negative gaps are retained rather than clipped to a positive display floor; heights across panels are therefore not directly comparable. The horizontal 1\% line marks the target. These are native penalty responses, which do not certify physical feasibility.

\FloatBarrier

\section{Problem definitions}\label{app:benchmarks}

Tables~\ref{tab:suite-opc}--\ref{tab:suite-catctl} identify the evaluated domains, discrete choices, constraints and formulation sources. Engineering comparisons require these details because catalog choices, physical scales and constraint variants can change the problem being optimized. BOCoDe supplies the ordinal formulations \citep{yu2026bocode}; the changes and constructed categorical instances are specified below. All problems minimize an objective, with physical feasibility $g(x)\leq0$; benchmark-response scoring is defined in Appendix~\ref{app:penalty}. Multi-objective sources use their 1st cost or weight objective.

Ordered catalogs are indexed into the printed physical grids, usually by $k\in\{0,\ldots,K-1\}$; native pressure-vessel gauges use $q\in\{1,\ldots,99\}$. These indices preserve catalog order; equal index steps need not represent equal physical increments. The discrete volume $V=\prod_jK_j$ counts all discrete combinations, including counts and nominal choices. Each optimizer receives the same declared domain.

\subsection{The reported suite, by tier}\label{app:suite-tables}
\newcommand{\dimsPressureVessel}{2/2/0}
\newcommand{\dimsConcreteBeam}{1/2/0}
\newcommand{\dimsCompressionSpring}{2/1/0}
\newcommand{\dimsSpeedReducer}{6/1/0}
\newcommand{\dimsClutchBrake}{0/5/0}
\newcommand{\dimsCantileverBeam}{5/5/0}
\newcommand{\dimsEulerBernoulli}{2/1/0}
\newcommand{\dimsWeldedBeamMixed}{2/2/0}
\newcommand{\dimsWeldedBeamCat}{4/0/1}
\newcommand{\dimsCantileverSection}{2/0/1}
\newcommand{\dimsSpringMaterial}{1/2/1}
\newcommand{\dimsPressureVesselHead}{2/2/1}
\newcommand{\dimsBraninLvgp}{1/0/1}
\newcommand{\dimsGoldsteinLvgp}{1/0/1}
\newcommand{\dimsCocaboFuncTwo}{2/0/2}
\newcommand{\dimsCocaboFuncThree}{2/0/3}
\newcommand{\dimsMixedAckley}{4/0/1}
\newcommand{\dimsHartmannCat}{4/0/2}

The tables list dimension $D$, the continuous/integer/categorical split $d$, discrete cardinalities $K$, the number of inequality constraints and the formulation source.

\begin{table}[htbp]
\centering
\small
\caption{Ordinal engineering tier ($N{=}8$), used for every OPC statistic. The $d$ column gives continuous/integer/categorical dimensions.}
\label{tab:suite-opc}
\begin{tabular}{@{}p{3.4cm}ccp{5.0cm}cp{3.2cm}@{}}
\toprule
\textbf{Problem} & $D$ & $d$ (c/i/k) & \textbf{Discrete structure ($K$)} & \textbf{Constr.} & \textbf{Source} \\
\midrule
Pressure vessel & 4 & \dimsPressureVessel{} & $T_s, T_h$ grid, $K=99$ each & 4 & \citep{sandgren1990pressure_vessel,gandomi2011firefly} \\
Reinforced concrete beam & 3 & \dimsConcreteBeam{} & $A_s$ catalog $K=76$; $h$ integer $K=13$ & 2 & \citep{amir1989reinforced,gandomi2011firefly} \\
Compression spring & 3 & \dimsCompressionSpring{} & $N$ integer, $K=14$ & 4 & \citep{belegundu1982compression_spring,gandomi2011firefly} \\
Speed reducer & 7 & \dimsSpeedReducer{} & $z$ integer, $K=12$ & 11 & \citep{golinski1973speed_reducer} \\
Multiple-disc clutch brake & 5 & \dimsClutchBrake{} & $r_i, r_o, Z$ integer; $t$ $K=5$, $F$ $K=41$ & 8 & \citep{kumar2020testsuite} \\
Stepped cantilever & 10 & \dimsCantileverBeam{} & 5 integer widths $x_i$, $K=5$ each & 11 & \citep{yang2012bat} \\
Euler--Bernoulli beam & 3 & \dimsEulerBernoulli{} & $I$ catalog, $K=12$ & 0 & \citep{cuesta2022mixed} \\
Welded beam (mixed) & 4 & \dimsWeldedBeamMixed{} & $h$ $K=750$, $l$ $K=1523$ & 4 & \citep{coello2002constraint} \\
\bottomrule
\end{tabular}
\end{table}

\begin{table}[htbp]
\centering
\small
\caption{Categorical-plus-continuous engineering tier ($N{=}4$): the 4 constructed problems. $d$ as in Table~\ref{tab:suite-opc}.}
\label{tab:suite-cpc}
\begin{tabular}{@{}p{3.4cm}ccp{5.0cm}cp{3.2cm}@{}}
\toprule
\textbf{Problem} & $D$ & $d$ (c/i/k) & \textbf{Discrete structure ($K$)} & \textbf{Constr.} & \textbf{Source} \\
\midrule
Welded-beam material & 5 & \dimsWeldedBeamCat{} & material $K=3$ & 5 & \citep{coello2002constraint} \\
Cantilever section & 3 & \dimsCantileverSection{} & shape $K=4$ & 2 & \citep{roustant2020group,saves2023mixedkernel} \\
Coil-spring material & 4 & \dimsSpringMaterial{} & $N$ integer $\in[1,70]$; $d$ catalog $V_d=11$; material $K=4$ & 7 & \citep{sandgren1990pressure_vessel,budynas2011shigley} \\
Pressure-vessel head type & 5 & \dimsPressureVesselHead{} & $T_s, T_h$ grid $K=99$ each; head $K=3$ & 4 & \citep{asmebpvc2025,yang2013pressurevessel} \\
\bottomrule
\end{tabular}
\end{table}

\begin{table}[htbp]
\centering
\small
\caption{Categorical synthetic benchmarks ($N{=}6$), including the baselines' home problems and 2 additional synthetic problems. All are unconstrained; $d$ is defined in Table~\ref{tab:suite-opc}.}
\label{tab:suite-catctl}
\begin{tabular}{@{}p{3.4cm}ccp{5.0cm}cp{3.2cm}@{}}
\toprule
\textbf{Problem} & $D$ & $d$ (c/i/k) & \textbf{Discrete structure ($K$)} & \textbf{Constr.} & \textbf{Source} \\
\midrule
Branin-LVGP & 2 & \dimsBraninLvgp{} & categorical $K=4$ & 0 & \citep{zhang2020lvgp} \\
Goldstein-LVGP & 2 & \dimsGoldsteinLvgp{} & categorical $K=5$ & 0 & \citep{zhang2020lvgp} \\
CoCaBO Func2C & 4 & \dimsCocaboFuncTwo{} & 2 categoricals, $K=3,5$ & 0 & \citep{ru2020cocabo} \\
CoCaBO Func3C & 5 & \dimsCocaboFuncThree{} & 3 categoricals, $K=3,5,4$ & 0 & \citep{ru2020cocabo} \\
Mixed Ackley & 5 & \dimsMixedAckley{} & categorical $K=4$ & 0 & \citep{wan2021casmopolitan} \\
Hartmann-6 categorical & 6 & \dimsHartmannCat{} & 2 categoricals, $K=5,4$ & 0 & \citep{wan2021casmopolitan} \\

\bottomrule
\end{tabular}
\end{table}

The engineering groups contain 8 ordinal and 4 categorical problems; synthetic benchmarks distinguish behavior on engineering formulations from behavior on standard test landscapes. The groups contain different problem identities, so their contrast does not isolate ordering alone. Repeated seeds estimate variation within these problems and do not add independent engineering applications.

\subsection{Ordinal-plus-continuous engineering tier}\label{app:bench-ordinal}

The domains below adapt the cited BOCoDe formulations \citep{yu2026bocode}. Only departures and exact catalogs are specified in detail; unchanged objective and constraint formulas follow the cited sources. Clutch brake is fully discrete, and so outside the ordinal--continuous interaction the rest of this tier probes. Table~\ref{tab:ordinal-raw-references} collects the numerical checks.

\paragraph{Pressure vessel.}
Use the fabrication-cost objective and 4 constraints of \citet{sandgren1990pressure_vessel,gandomi2011firefly}, with gauge thicknesses $T_s,T_h\in\{0.0625k:k=1,\ldots,99\}$ and $R,L\in[10,200]$ ($V=9801$). The length domain makes $L\leq240$ redundant. Continuous-thickness references do not apply to this grid; the head-type construction below uses separate rounded volume coefficients.

\paragraph{Reinforced concrete beam.}
The concrete-beam formulation follows \citet{amir1989reinforced,gandomi2011firefly}, with integer $h\in\{28,\ldots,40\}$, continuous $b\in[5,10]$ and $A_s$ in this 76-entry catalog:
\begin{quote}\small
0.2, 0.31, 0.4, 0.44, 0.6, 0.62, 0.79, 0.8, 0.88, 0.93, 1.0, 1.2, 1.24, 1.32, 1.4, 1.55, 1.58, 1.6, 1.76, 1.8, 1.86, 2.0, 2.17, 2.2, 2.37, 2.4, 2.48, 2.6, 2.64, 2.79, 2.8, 3.0, 3.08, 3.1, 3.16, 3.41, 3.52, 3.6, 3.72, 3.95, 3.96, 4.0, 4.03, 4.2, 4.34, 4.4, 4.65, 4.74, 4.8, 4.84, 5.0, 5.28, 5.4, 5.53, 5.72, 6.0, 6.16, 6.32, 6.6, 7.11, 7.2, 7.8, 7.9, 8.0, 8.4, 8.69, 9.0, 9.48, 10.27, 11.0, 11.06, 11.85, 12.0, 13.0, 14.0, 15.0.
\end{quote}
The evaluated expressions are $f=29.4A_s+0.6bh$, $g_1=h/b-4$ and $g_2=180+7.35A_s^2/b-A_sh$, with coefficient 7.35 rather than 7.375. The integer dimension is $h$ and the continuous dimension $b$; their domains must not be interchanged.

\paragraph{Compression spring.}
Use the volume objective and 4 constraints of \citet{belegundu1982compression_spring,gandomi2011firefly}, with integer coil count $N\in\{2,\ldots,15\}$ ($V=14$) and continuous diameters $d\in[0.05,1]$, $D\in[0.25,1.3]$. At the singular case $D=d$, the benchmark applies its nonfinite-response rule. The material-dependent spring below is a different formulation.

\paragraph{Speed reducer.}
We use the independent 11-constraint Golinski formulation \citep{golinski1973speed_reducer,golinski1970optimal,lin2013speedreducer}, minimizing gearbox weight. Bounds are $b\in[2.6,3.6]$, $m\in[0.7,0.8]$, $z\in\{17,\ldots,28\}$, $L_1,L_2\in[7.3,8.3]$, $d_1\in[2.9,3.9]$ and $d_2\in[5,5.5]$ ($V=12$). Relative to the nine-constraint BOCoDe variant \citep{yang2012bat}, the changed constraints are
\begin{align*}
g_5&=\frac{\sqrt{(745L_1/(mz))^2+16.9\times10^6}}{110d_1^3}-1\leq0,\\
g_{10}&=\frac{1.5d_1+1.9}{L_1}-1\leq0,\qquad
g_{11}=\frac{1.1d_2+1.9}{L_2}-1\leq0.
\end{align*}
The cited BOCoDe variant uses $1.69\times10^6$ in $g_5$ and omits $g_{10},g_{11}$. We use the $L_2$ lower bound 7.3 rather than the alternative 7.8.

The weight objective and remaining constraints follow \citet{golinski1973speed_reducer,golinski1970optimal}.

\paragraph{Multiple-disc clutch brake.}
The mass objective and 8 inequalities follow the CEC 2020 problem formulation as evaluated by BOCoDe 1.0.0 \citep{kumar2020testsuite,yu2026bocode}. We use the fully discrete domain $r_i\in\{60,\ldots,80\}$, $r_o\in\{90,\ldots,110\}$, $Z\in\{2,\ldots,9\}$, $t\in\{1,1.5,2,2.5,3\}$ and $F\in\{600,610,\ldots,1000\}$ ($V=723240$). The force catalog restricts the original continuous $[0,1000]$ interval.

The constants are $\rho=7.8\times10^{-6}$, $\mu=0.6$, $n=250$, $I_z=55$, $M_f=3$, $M_s=40$, $s=1.5$, $T_{\max}=15$, $\Delta R=20$, $\Delta t=0.5$, $L_{\max}=30$, $p_{\max}=1$ and $V_{\max}=10$. The evaluated expressions are
\begin{align*}
f&=\pi(r_o^2-r_i^2)t(Z+1)\rho,\quad
A=\pi(r_o^2-r_i^2),\quad p=F/A,\\
R_{sr}&=\frac{2(r_o^3-r_i^3)}{3r_o^2r_i^2},\quad
V_{sr}=\pi R_{sr}n/30,\quad \omega=\pi n/30,\\
M_h&=\frac{2\mu FZ(r_o^3-r_i^3)}{3(r_o^2-r_i^2)},\qquad
T=I_z\omega/(M_h+M_f),\\
g&=\bigl(r_i-r_o+\Delta R,\;(Z+1)(t+\Delta t)-L_{\max},\;
p-p_{\max},\\
&\hspace{1.6em}pV_{sr}-p_{\max}V_{\max},\;V_{sr}-V_{\max},\;
T-T_{\max},\;sM_s-M_h,\;-T\bigr).
\end{align*}
The retained CEC denominator in $R_{sr}$ gives inverse-length units for length-valued radii \citep{kumar2020testsuite}. These results concern the stated numerical formulation; physical dimensional reconciliation would define a different problem.

\paragraph{Stepped cantilever.}
The five-segment beam retains the stress and aspect-ratio constraints of \citet{yang2012bat}, with volume $f=L\sum_{i=1}^5b_i h_i$. We discretize widths to $b_i\in\{1,\ldots,5\}$, keeping heights $h_i\in[30,65]$ continuous. Segments run from fixed end to tip, with $P=50000$, segment length $L=100$ and $V=3125$, the loading and geometry of the same source. We replace the design-independent deflection expression in the reference implementation by
\begin{equation*}
\delta=\frac{PL^3}{3E}\sum_{i=1}^5\frac{k_i}{I_i}\leq2.7,
\qquad E=2\times10^7,\quad I_i=\frac{b_i h_i^3}{12},\quad
k=(61,37,19,7,1).
\end{equation*}
The remaining constraints are $6PL(6-i)/(b_i h_i^2)\leq14000$ and $h_i/b_i\leq20$.

\paragraph{Euler--Bernoulli beam bending.}
For the beam-bending formulation of \citet{cuesta2022mixed}, $x_1,x_2\in[0,1]$, $L=10+10x_1$, $S=1+x_2$, $E=P=600$ and $\alpha=60$. We replace the relaxed inertia coordinate by the ordered catalog
\begin{equation*}
I\in\{0.080,0.083,0.086,0.092,0.133,0.136,0.138,0.139,0.360,0.363,0.369,0.380\}.
\end{equation*}
Ordinal indices address this catalog ($V=12$). The unconstrained objective is $PL^3/(3ES^2I)+\alpha LS$; Table~\ref{tab:ordinal-raw-references} reports its reference check.

\paragraph{Welded beam.}
We retain the cost objective $f=1.10471h^2l+0.04811tb(14+l)$ and four-constraint BOCoDe/BoTorch formulation. Its shear expression differs from the classical formulation of \citet{coello2002constraint}, as shown by $J_{\mathrm{ord}}$ below. The source domains are $h,b\in[0.125,5]$ and $l,t\in[0.1,10]$. It uses
\[
J_{\mathrm{ord}}=\sqrt{2}hl\left(l^2/12+(h+t)^2/4\right),\qquad
P_c=64746.022(1-0.0282346t)tb^3,
\]
with the shear-combination expression defined for the categorical construction below, using this halved $J$. Its four normalized residuals are $(\tau/13600-1,\;6PL/(30000bt^2)-1,\;(h-b)/4.875,\;(P-P_c)/P)$, with the same standard loading $P=6000$ and span $L=14$ as the categorical construction; there is no deflection residual. The classical welded-beam reference does not transfer to this constraint variant.

The ordinal member changes the weld domains to $h\in\{0.125+0.0065k\}_{k=0}^{749}$ and $l\in\{0.1+0.0065k\}_{k=0}^{1522}$; $t,b$ retain their continuous domains. The categorical material construction below also changes the constraint formulation: it doubles the shear moment and adds deflection. Thus an ordinal--categorical comparison changes more than variable representation.

\subsubsection{Numerical raw-constrained reference audit}\label{app:ordinal-reference-audit}
These numerical checks verify the stated formulations, not the feasibility of optimizer-returned designs. All discrete combinations were considered; multistart SLSQP optimizes continuous variables where present \citep{nocedal2006numerical,yang2013pressurevessel}. Clutch brake is entirely discrete, so complete enumeration certifies its reference exactly; every other row ends in a continuous local search, which does not. Welded beam screens 1,142,250 discrete combinations and refines 654 with continuous optimization. Acceptance requires every residual to be at most $10^{-5}$, except speed reducer ($10^{-4}$); Euler--Bernoulli is unconstrained. Table~\ref{tab:ordinal-raw-references} reports the attained objective, largest evaluated residual and search procedure. Continuous local searches do not certify global optimality. These checks are separate from the empirical response targets.

\begin{table}[htbp]
\centering\small
\caption{Attained ordinal raw-objective references under the stated physical constraints. Maximum $g$ is the largest evaluated residual. The final column identifies the numerical search procedure.}
\label{tab:ordinal-raw-references}
\begin{tabular}{@{}lrrp{4.5cm}@{}}
\toprule
Problem & Raw reference & Maximum $g$ & Search procedure\\
\midrule
Pressure vessel & 6059.7080 & $8.94\times10^{-7}$ & Multistart SLSQP\\
Reinforced concrete beam & 359.20795 & $9.54\times10^{-7}$ & Multistart SLSQP\\
Compression spring & 0.012666016 & $3.58\times10^{-7}$ & Multistart SLSQP\\
Speed reducer & 2994.471065 & $8.37\times10^{-10}$ & Multistart SLSQP\\
Clutch brake & 0.2352424562 & 0 & Complete discrete enumeration\\
Stepped cantilever & 67862.1016 & 0 & Multistart SLSQP\\
Euler--Bernoulli & 1286.96619 & --- & Multistart SLSQP\\
Welded beam (mixed) & 2.3868718 & $3.59\times10^{-7}$ & Discrete screening and continuous refinement\\
\bottomrule
\end{tabular}
\end{table}
\subsection{Categorical-plus-continuous tier}\label{app:bench-categorical}

The 4 constructions add material, section or head-type choices to established engineering models \citep{coello2002constraint,roustant2020group,saves2023mixedkernel,sandgren1990pressure_vessel,budynas2011shigley,yang2013pressurevessel,asmebpvc2025}. The equations, domains and coefficients below define the tested instances; costs, wall ratios and forming factors are fixed benchmark assumptions. Head-type vessel and material spring also retain ordered gauges or counts. All use the normalized residuals below in
\[
H(x)=\min\!\left\{f(x)+10^5\sum_j[\widetilde g_j(x)]_+^2,10^6\right\}.
\]
The penalty uses the residual without a feasibility tolerance; tolerances stated for reference checks do not alter this response.

\paragraph{Welded beam, categorical material.}
This construction uses classical welded-beam shear and material-dependent buckling with deflection \citep{coello2002constraint}; relative to the ordinal instance, it changes the shear expression and adds a constraint as well as material choice. Continuous domains are $h,b\in[0.125,5]$ and $l,t\in[0.1,10]$, in inches, and material order is steel, aluminum 6061-T6, titanium Ti-6Al-4V. With the standard welded-beam loading $P=6000$~lb and span $L=14$~in of \citet{coello2002constraint}, define
\begin{align*}
f&=1.10471h^2l+0.04811c_mtb(14+l),\\
\tau'&=\frac{P}{\sqrt{2}hl},\quad
M=P(L+l/2),\quad R=\sqrt{l^2/4+(h+t)^2/4},\\
J&=2\sqrt{2}hl\left(l^2/12+(h+t)^2/4\right),\quad \tau''=MR/J,\\
\tau&=\sqrt{(\tau')^2+\tau'\tau''l/R+(\tau'')^2},\\
\sigma&=\frac{6PL}{bt^2},\qquad \delta=\frac{4PL^3}{Et^3b},\\
P_c&=\frac{4.013E\sqrt{t^2b^6/36}}{L^2}
\left(1-\frac{t}{2L}\sqrt{\frac{E}{4G}}\right).
\end{align*}
The 5 implemented residuals are
\[
\widetilde g=\left(\frac{\tau}{\tau_{\max}}-1,
\frac{\sigma}{\sigma_{\max}}-1,\frac{h-b}{5},
\frac{\delta}{0.25}-1,\frac{P-P_c}{P}\right).
\]
Table~\ref{tab:wbcat-materials} fixes the material-dependent coefficients, including rounded stress allowables and relative costs. Table~\ref{tab:wbcat-conditional} gives the attained per-material references; their order does not imply an ordering of every design.

\begin{table}[htbp]
\centering\small
\caption{Welded-material coefficients in declared label order. Moduli and allowable stresses are in psi; $c_m$ is a relative cost parameter.}
\label{tab:wbcat-materials}
\begin{tabular}{@{}lrrrrr@{}}
\toprule
Material & $E$ & $G$ & $\sigma_{\max}$ & $\tau_{\max}$ & $c_m$\\
\midrule
Steel & $30\times10^6$ & $12\times10^6$ & 30000 & 13600 & 1.0\\
Aluminum & $10\times10^6$ & $3.8\times10^6$ & 33000 & 15000 & 1.1\\
Titanium & $16.5\times10^6$ & $6.2\times10^6$ & 100000 & 45000 & 8.0\\
\bottomrule
\end{tabular}
\end{table}

\begin{table}[htbp]
\centering\small
\caption{Attained per-material raw-objective references, accepting normalized residuals at most $10^{-7}$ in multistart SLSQP checks. These numerical values are separate from the response targets.}
\label{tab:wbcat-conditional}
\begin{tabular}{@{}lr@{}}
\toprule
Material & Raw reference\\
\midrule
Steel & 1.725\\
Aluminum & 2.157\\
Titanium & 7.416\\
\bottomrule
\end{tabular}
\end{table}

\paragraph{Cantilever with categorical cross-section shape.}
Width $b\in[0.5,10]$ in and height $h\in[0.5,20]$ in are continuous; the nominal levels, in order, are solid rectangle, ellipse, hollow box and I-beam. The objective is $f=c_sA_s(b,h)$, where Table~\ref{tab:section-constants} gives the exact source area and second moment. The hollow-box wall is $0.1\min(b,h)$; I-beam web and flange thicknesses are $0.1b$ and $0.1h$. These fixed ratios are design idealizations. The steel properties $E=30\times10^6$~psi and the $30000$~psi allowable are standard handbook values and the section-property formulas are textbook \citep{budynas2011shigley}; the load, span and deflection limit are a declared operating point for this instance rather than values carried from a cited study. With $P=1000$ lb, $L=100$ in, $E=30\times10^6$ psi, allowable stress $30000$ psi and deflection limit $0.5$ in,
\[
\sigma=\frac{PLh}{2I_s},\qquad \delta=\frac{PL^3}{3EI_s},\qquad
\widetilde g=\left(\frac{\sigma}{30000}-1,\frac{\delta}{0.5}-1\right).
\]
There is no slenderness constraint. These 4 section formulas and domains define a distinct instance from the cited precedents \citep{roustant2020group,saves2023mixedkernel}. References here are constructed exactly as in Appendix~\ref{app:bench-ordinal}: all discrete combinations are considered and multistart SLSQP optimizes the continuous variables. Under normalized residual tolerance $10^{-7}$, the smallest attained reference is approximately $3.6294$ for the hollow box. This is the only categorical reference with no literature anchor, so it was additionally cross-checked against an independent dense grid per shape.

\begin{table}[htbp]
\centering\small
\caption{Cantilever section formulas and fabrication-cost parameters. Cutout dimensions are clamped at zero in the source; all dimensions here remain positive under the stated domains.}
\label{tab:section-constants}
\begin{tabular}{@{}lcll@{}}
\toprule
Shape & $c_s$ & Area $A_s$ & Second moment $I_s$\\
\midrule
Rectangle & 1.0 & $bh$ & $bh^3/12$\\
Ellipse & 1.35 & $\pi bh/4$ & $\pi bh^3/64$\\
Hollow box & 2.6 & $bh-b_i h_i$ & $(bh^3-b_i h_i^3)/12$\\
I-beam & 3.4 & $bh-w_i h_i$ & $(bh^3-w_i h_i^3)/12$\\
\bottomrule
\end{tabular}

For the box, $t_w=0.1\min(b,h)$, $b_i=\max(b-2t_w,0)$ and $h_i=\max(h-2t_w,0)$. For the I-beam, $w_i=\max(b-0.1b,0)$ and $h_i=\max(h-2(0.1h),0)$.
\end{table}

\paragraph{Coil spring with categorical wire material.}
This is a material-dependent Sandgren-style spring construction \citep{sandgren1990pressure_vessel,budynas2011shigley}. Mean diameter $D\in[0.6,3]$ in is continuous; active-coil count $N\in\{1,\ldots,70\}$ and wire-gauge index are ordered. The complete inch-valued wire catalog, verified against the Sandgren gauge catalog, is
\[
d\in\{0.207,0.225,0.244,0.263,0.283,0.307,0.331,0.362,0.394,0.4375,0.500\}.
\]
There are 4 nominal materials in Table~\ref{tab:spring-materials}, so the full discrete volume is $70\times11\times4=3080$. The material law is $\tau_{\mathrm{allow}}(d)=10^3\xi A_0/d^m$ in psi, with $d$ in inches and $A_0$ in kpsi\,in$^m$. The factor $10^3$ converts the stress coefficient to psi. The fixed $G$ and $\xi$ values use a diameter-band midpoint and lower-bound rule, respectively; Table~\ref{tab:spring-materials} also fixes the relative wire costs.

With maximum force $F_{\max}=1000$ lb and preload $F_p=300$ lb, define
\begin{align*}
C&=D/d,\quad C_f=\frac{4C-1}{4C-4}+\frac{0.615}{C},\quad
\tau=\frac{8C_fF_{\max}D}{\pi d^3},\\
K_r&=\frac{Gd^4}{8ND^3},\quad
l_f=\frac{F_{\max}}{K_r}+1.05(N+2)d,\\
\delta_p&=F_p/K_r,\quad \delta_w=(F_{\max}-F_p)/K_r,\quad
f=c_m\pi^2Dd^2(N+2)/4.
\end{align*}
The 7 normalized residuals are
\begin{align*}
\widetilde g_1&=\tau/\tau_{\mathrm{allow}}-1,&
\widetilde g_2&=l_f/14-1,&
\widetilde g_3&=(0.2-d)/0.2,\\
\widetilde g_4&=(D+d)/3-1,&
\widetilde g_5&=(3-C)/3,&
\widetilde g_6&=\delta_p/6-1,\\
\widetilde g_7&=(1.25-\delta_w)/1.25.&&&&
\end{align*}
The constraints cover shear, free length, wire and outside diameter, spring index, preload deflection and working deflection; there is no surge-wave constraint. Enumerating all 3,080 discrete combinations with a 1-dimensional feasibility search at tolerance $10^{-9}$ attains the smallest reference with chrome-vanadium, approximately $16.513$.

\begin{table}[htbp]
\centering\small
\caption{Spring material parameters in declared label order. $G$ is in psi; $A_0$ is in kpsi\,in$^m$; $\xi$, $m$ and $c_m$ are dimensionless.}
\label{tab:spring-materials}
\begin{tabular}{@{}lrrrrr@{}}
\toprule
Material & $G$ & $A_0$ & $m$ & $\xi$ & $c_m$\\
\midrule
Hard-drawn A227 & $11.5\times10^6$ & 140 & 0.190 & 0.45 & 1.0\\
Music wire A228 & $11.75\times10^6$ & 201 & 0.145 & 0.45 & 2.6\\
Chrome-vanadium A232 & $11.2\times10^6$ & 169 & 0.168 & 0.65 & 3.1\\
Chrome-silicon A401 & $11.2\times10^6$ & 202 & 0.108 & 0.65 & 4.0\\
\bottomrule
\end{tabular}
\end{table}

\paragraph{Pressure vessel with categorical head type.}
This engineering-inspired construction adds 3 head labels to the gauge-indexed pressure vessel. Thicknesses are $T_s=0.0625q_s$ and $T_h=0.0625q_h$ in, where $q_s,q_h\in\{1,\ldots,99\}$; $R,L\in[10,200]$ in. Head order and all 3 coefficient sets are given in Table~\ref{tab:head-constants}. The per-head thickness factors are exact ratios of the ASME UG-32 thickness formulas \citep{asmebpvc2025}; the hemispherical and ellipsoidal two-head volume coefficients are closed-form, while the torispherical coefficient is a declared approximation for a standard $L=D$, $r=0.06D$ head and the forming factors are a declared cost proxy normalized to the hemispherical head. The full discrete volume is $99^2\times3=29403$. With thickness factor $a_c$, two-head volume coefficient $v_c$ and forming factor $c_c$,
\begin{align*}
f&=0.6224T_sRL+1.7781c_cT_hR^2+3.1661T_s^2L+19.84T_s^2R,\\
\widetilde g_1&=0.0193R/T_s-1,\qquad
\widetilde g_2=a_cR/T_h-1,\\
\widetilde g_3&=1-\frac{\pi R^2L+v_cR^3}{1296000},\qquad
\widetilde g_4=L/240-1.
\end{align*}
The length residual is redundant for $L\le200$. Table~\ref{tab:head-constants} supplies the ASME-inspired rounded thickness factors \citep{asmebpvc2025}, approximate head-volume coefficients and relative forming costs. These coefficients define the benchmark rather than certify code compliance.

The hemispherical setting reproduces cost $6059.7143$ \citep{yang2013pressurevessel}. Continuous relaxation followed by nearby-gauge searches attains approximately $8157$ and $10176$ for the other levels, accepting normalized residuals up to $10^{-6}$. This partial head/gauge search does not certify a global ranking.

\begin{table}[htbp]
\centering\small
\caption{Pressure-vessel head coefficients in declared label order. $v_cR^3$ is the combined volume of two heads; $c_c$ multiplies only the head-cost term.}
\label{tab:head-constants}
\begin{tabular}{@{}lrrr@{}}
\toprule
Head & Thickness factor $a_c$ & Two-head volume $v_c$ & Forming $c_c$\\
\midrule
Hemispherical & 0.00954 & 4.18879 & 1.00\\
Ellipsoidal & 0.01908 & 2.09440 & 0.92\\
Torispherical & 0.03378 & 1.29440 & 0.85\\
\bottomrule
\end{tabular}
\end{table}

\subsection{Ordering within the constructed categorical problems}\label{app:latent-order}
Nominal names can conceal useful physical similarities \citep{zhang2020lvgp}. In welded material and pressure head, the best costs found increase in listed category order; cantilever section and spring material favor the 3rd listed category. HEBO-TabPFN ranks first or tied first on the 2 increasing-cost cases, which are also the 2 cases with 3 rather than 4 nominal levels (Table~\ref{tab:hebo-category-order}). Ordering, cardinality and problem identity are therefore confounded. A direct diagnostic would permute labels while preserving physical mappings, equations and valid initial designs, then rerun the complete optimizers \citep{garrido2020dealing,zhang2020lvgp}.

\begin{table}[htbp]
\centering\small
\caption{Descriptive HEBO attainment on categorical engineering problems. Counts use 10 seeds and the fixed targets; $K$ is nominal cardinality. Rank is within the 13-configuration categorical roster of Figure~\ref{fig:rank-matched}, with tied ranks averaged. Rank differences are not uncertainty estimates.}
\label{tab:hebo-category-order}
\begin{tabular}{@{}lrrrr@{}}
\toprule
Problem & $K$ & HEBO-GP hits & HEBO-TabPFN hits & HEBO-TabPFN rank\\
\midrule
Welded material & 3 & 4 & 5 & 1.0\\
Pressure head & 3 & 4 & 10 & 1.5\\
Cantilever section & 4 & 7 & 2 & 9.0\\
Spring material & 4 & 10 & 9 & 6.5\\
\bottomrule
\end{tabular}
\end{table}

\subsection{Synthetic benchmarks}\label{app:bench-controls}\label{app:bench-lvgp}

The standard synthetic formulas follow their cited sources; evaluated domains and categorical mappings are specified here and in Table~\ref{tab:suite-catctl}.

\paragraph{Mixed Ackley and Hartmann.}
Mixed Ackley has 4 continuous dimensions $x\in[-32.768,32.768]^4$ and 1 categorical rescaling $s_c\in\{1,2,4,8\}$, with $f(x,c)=\mathrm{ackley}(s_cx)$ \citep{wan2021casmopolitan}. Categorical Hartmann-6 retains 4 continuous coordinates in $[0,1]^4$ and recasts 2 coordinates as nominal choices of cardinalities 5 and 4 \citep{wan2021casmopolitan}.

\paragraph{CoCaBO benchmarks.}
Func2C and Func3C follow the coupled constructions of \citet{ru2020cocabo}. Both have 2 continuous coordinates in $[-1,1]^2$, scaled by 2 internally; their nominal cardinalities are $(3,5)$ and $(3,5,4)$, respectively.

\paragraph{LVGP benchmarks.}
The qualitative-factor constructions of \citet{zhang2020lvgp} use the standard Branin and Goldstein--Price objectives with 1 coordinate declared nominal. Branin has continuous $x_1\in[-5,10]$ and nominal $x_2\in\{0,5,10,15\}$. Goldstein--Price has continuous $x_1\in[-2,2]$ and nominal $x_2\in\{-2,-1,0,1,2\}$.

\paragraph{Ordinal synthetic benchmarks.}
The COCO bbob-mixint subset uses $D=10$ and functions $\{1,2,3,6,8,10,12,13,15,16,19,20,21,23,24\}$, covering the 5 BBOB landscape groups \citep{tusar2019mixint,hansen2009bbob}. The categorical synthetic benchmarks do not provide an analogous structural twin of the ordinal engineering group.

The constructed categorical engineering problems use at least 3 nominal levels to examine representation across several alternatives; numerical indexing then imposes pairwise distances without guaranteed physical meaning \citep{garrido2020dealing,zhang2020lvgp,krummenauer2022encoding,iyer2022descriptor}. This scope does not address the full range of binary engineering decisions.

\FloatBarrier

\clearpage

\section{Configuration details}\label{sec:frameworks}

The comparisons use established EI, trust-region and acquisition-ensemble procedures \citep{jones1998efficient,eriksson2019scalable,cowenrivers2022hebo,lyu2018mace}. Below we specify choices that affect the tested mixed-variable configurations: valid-level projection, preprocessing, predictive summaries, search effort and initialization.

\subsection{Evaluation protocol and frozen model}\label{sec:fw-loop}\label{alg:loop}\label{sec:fw-ei}\label{app:instrument}

The intended budget is 20 Sobol initial evaluations and 200 sequential evaluations at batch size 1, with 10 seeds per problem. Every benchmark evaluation after initialization counts toward that budget; surrogate predictions and inner acquisition search do not. Plain, single-region and HEBO configurations retain observations. The plain pair shares its initialization procedure, while projection and restart rules differ across search approaches (Appendix~\ref{app:confinement-campaign}). These settings determine which valid catalog choices are evaluated and how the observed responses enter the surrogate.

TabPFN-v3 remains frozen, using package version 8.0.8, 8 estimators, the default low-memory fitting interface and package preprocessing, without weight updates or recalibration \citep{grinsztajn2026tabpfn3}. Plain search follows \citet{qian2025mvbo}, scoring 2,000 Sobol candidates after valid-level projection. Both plain baselines use EI: the GP uses Gaussian EI, while TabPFN integrates EI over its predictive bins \citep{muller2023pfns4bo}. Table~\ref{tab:hp-arms} records numerical scaling, response transformations and search-specific departures. Related work trains PFNs on mixed-variable GP priors \citep{shinners2025mixedvariable}; here we evaluate an existing frozen TabPFN checkpoint.

\subsection{Trust-region and HEBO configurations}\label{sec:fw-tr}

The numerical trust region follows \citet{eriksson2019scalable}, with coordinates normalized by the declared bounds. Candidates are generated in a box of side length $L$ around the best observed design, clipped to $[0,1]^d$, using isotropic coordinate weights $w_j=1$. Constant coordinates are fixed; nominal coordinates are generated as indices $0,\ldots,K_j-1$. Discrete proposals are rounded and clamped to valid levels before scoring, which can move them outside the relaxed box. The surrogate retains all observations rather than fitting only a local context.

Region length starts at $0.8$, is capped at $1.6$, and has minimum $2^{-7}$. A success requires $y_{\mathrm{next}}<y^+-10^{-3}\max(1,|y^+|)$; every smaller response still updates the incumbent. After 10 consecutive successes the length doubles; after $\max(4,\lceil d/3\rceil)$ consecutive failures it halves. Below the minimum, it resets to $0.8$ around the incumbent without reinitialization evaluations. Both surrogates score 2,000 projected candidates: GP uses batch-size-1 log-EI \citep{ament2023logei}, and TabPFN uses bin-integrated EI. Both configurations optimize the same criterion. The log reformulation shares the maximizer of expected improvement and corrects an underflow specific to the closed-form Gaussian expression; the bin-integrated form, a finite sum over predictive bins, does not share that pathology and needs no correction. Plain analytic EI on the GP would therefore have handicapped it where TabPFN is unaffected. Failed fitting or a degenerate TabPFN context triggers a projected random proposal from the region.

HEBO uses its Gaussian-moment MACE ensemble and NSGA-II population search \citep{cowenrivers2022hebo,lyu2018mace,deb2002nsga2}, with population 100 and 100 generations. It excludes observed candidates, replenishes with quasi-Sobol draws when needed, and selects 1 uniformly. HEBO-TabPFN supplies predictive-bin mean and variance, rather than bin-integrated EI, and zero model noise; HEBO-GP supplies learned likelihood noise. HEBO's noise perturbations and underflow approximations are retained. These inner search steps consume predictions rather than benchmark evaluations. The preprocessing and acquisition differences in Table~\ref{tab:hp-arms} remain when candidate counts are equalized.

\subsection{Discrete treatment and method coverage}\label{sec:fw-baselines}

Table~\ref{tab:treatment} records how the tested adapters interpret ordered levels and nominal choices. Integer-aware treatments preserve adjacency; numerical indices for nominal choices can impose distances unrelated to physical similarity \citep{garrido2020dealing,zhang2020lvgp,bliek2020mvrsm}.

\Needspace{30\baselineskip}
{\footnotesize
\begin{longtable}{@{}p{3.1cm}p{5.0cm}p{5.7cm}@{}}
\caption{Treatment of ordered and nominal variables in the principal configurations. Treatments for the additional configurations are specified in Table~\ref{tab:hp-arms}. Projection maps acquisition proposals to valid discrete values. Nominal treatment is not uniform across the TabPFN configurations; see the note below the table.}\label{tab:treatment}\\
\toprule
\textbf{Method} & \textbf{Ordered levels} & \textbf{Nominal choices} \\
\midrule
\endfirsthead
\multicolumn{3}{l}{\itshape Table~\ref{tab:treatment} continued}\\
\toprule
\textbf{Method} & \textbf{Ordered levels} & \textbf{Nominal choices} \\
\midrule
\endhead
\bottomrule
\endfoot
GP & Numerical ARD covariance; candidates projected before scoring & Numerical indices in the same covariance \\
TabPFN & Numerical preprocessing on ordered grids & Declared categorical; package categorical preprocessing \\
GP-TR, TabPFN-TR & Numerical region generation followed by projection & Numerical region generation; GP fits numerical indices, TabPFN receives categorical declarations \\
HEBO-GP, HEBO-TabPFN & HEBO integer declarations & Declared as integer indices, entering the numerical block; TabPFN receives no explicit categorical metadata \\
\end{longtable}
}

Among the TabPFN configurations the nominal treatment is not uniform: plain TabPFN and TabPFN-TR both receive categorical declarations, while HEBO-TabPFN passes nominal choices into the numerical block with no explicit categorical metadata. Differences between HEBO-TabPFN and plain TabPFN on the categorical groups therefore carry this treatment change as well as the search change. Every method in the rank and convergence panels has 10 finite, 200-iteration response trajectories on every problem in its stated group.

\phantomsection\label{sec:fw-pr}\label{app:wrapper-contract}
The reported field contains the same 13 configurations in every benchmark group, each with complete problem--seed coverage. These searches differ in preprocessing, acquisition and candidate generation and are configuration comparisons rather than matched component ablations. Appendix~\ref{app:lomo} tests reference-field sensitivity.

Both principal trust-region configurations score 2,000 candidates, but other adapter settings differ. TabPFN-TR uses the confinement campaign on ordinal engineering and an additional campaign on the other 25 problems; mixed campaigns, commits and machines do not establish a fully paired comparison.

\Needspace{8\baselineskip}
\subsection{Model and acquisition settings}\label{app:hyperparameters}

Table~\ref{tab:hp-arms} specifies the main configurations. The plain pair and the principal single-region pair use 2,000 candidates; equal counts do not remove differences in initial-design projection, preprocessing or acquisition. The equal-candidate confinement experiment uses these same 4 configurations rather than an additional method.

{\small
\begin{longtable}{@{}p{2.6cm}p{11.2cm}@{}}
\caption{Model, preprocessing and acquisition settings for the main configurations. All retain the observations.}\label{tab:hp-arms}\\
\toprule
\textbf{Configuration} & \textbf{Settings} \\
\midrule
\endfirsthead
\multicolumn{2}{l}{\itshape Table~\ref{tab:hp-arms} continued}\\
\toprule
\textbf{Configuration} & \textbf{Settings} \\
\midrule
\endhead
\bottomrule
\endfoot
Plain GP & Exact single-task GP with ARD RBF covariance, fitted by marginal likelihood \citep{balandat2020botorch}. Numerical columns receive empirical min--max scaling and candidate clamping to $[0,1]$; nominal indices remain unchanged. GP input normalization and response standardization are also applied. Gaussian EI over 2,000 projected Sobol candidates. \\
Plain TabPFN & Frozen TabPFN-v3 with 8 estimators and package preprocessing. The same empirical numerical scaling, clamping and response standardization as plain GP; nominal choices are declared categorical. Bin-integrated EI over the same 2,000-candidate procedure. \\
GP-TR & The same GP family, fitted to full-bound-normalized inputs and negated, standardized responses. Numerical nominal indices; log-EI at batch size one over 2,000 projected Sobol candidates. Region and reset rules follow Appendix~\ref{sec:fw-tr}. \\
TabPFN-TR & The same frozen TabPFN with 8 estimators, original projected coordinates and responses, categorical declarations and package preprocessing. Bin-integrated EI over 2,000 projected Sobol candidates; isotropic region and reset rules follow Appendix~\ref{sec:fw-tr}. \\
HEBO-GP & HEBO 0.3.6: scaled ARD Mat\'ern-3/2 covariance, constant mean and Gaussian likelihood. Numerical scaling to $[-1,1]$ and target standardization; GP training uses preconditioned stochastic-gradient Langevin dynamics, learning rate 0.01, 100 epochs and noise lower bound $8\times10^{-4}$. HEBO target power transform and Gaussian-moment MACE; NSGA-II population 100 and 100 generations. Integer and nominal indices enter the numerical block. \\
HEBO-TabPFN & The same outer HEBO target transform and population search. Frozen-TabPFN fitting with 8 estimators; numerical columns scaled to $[0,1]$ using full bounds and no extra adapter response standardizer. No explicit categorical metadata under integer declarations, although package inference remains possible. Predictive mean and variance feed Gaussian-moment MACE; variance floor $10^{-12}$ and zero model-noise output. \\
Warped GP & Native single-task GP with the plain GP pipeline, learned Kumaraswamy input warp after normalization, Gaussian EI and 2,000 projected full-domain Sobol candidates. This is the native warped-GP branch, rather than the external HEBO package. \\
GP trust-region MACE (Pareto-front selection) & GP trust-region parent with its full-bound normalization, negated standardized response and 2,000 projected Sobol candidates. Gaussian-moment MACE supplies a Pareto front followed by uniform selection. The selected principal GP-TR control comes from a different historical campaign. \\
GP trust-region MACE (NSGA-II search) & The GP TR-MACE branch with NSGA-II, population 100 and 100 generations, and incumbent injection. The nominal 10,000 population-generation product excludes additional scoring work; optimizer, effort and incumbent handling change together. \\
TabPFN-TR-MACE (Sobol) & Frozen TabPFN with snapped unit-cube coordinates, no explicit categorical metadata, and a negated response with a standardized maximization guard. Predictive quantiles feed MACE with Pareto/uniform selection. Search uses 512 Sobol proposals plus discrete neighbors, a continuous box and joint discrete Hamming/step constraints. \\
TabPFN-TR-MACE (NSGA-II) & The same TabPFN quantile-MACE fit with NSGA-II, population 100 and 100 generations, explicit discrete-neighbor augmentation and incumbent injection. Per-coordinate discrete windows replace the joint Hamming constraint. Optimizer, effort, neighborhood and incumbent handling change together. \\
HEBO-GP (documented 25-generation search budget) & The external HEBO-GP pipeline with population 100 and a documented 25-generation acquisition-search budget. The generation cap can be overridden at launch; interpretation uses the campaign and runtime evidence, rather than the configuration name alone. \\
HEBO-TabPFN (documented 25-generation search budget) & The HEBO-TabPFN pipeline with population 100 and a documented 25-generation acquisition-search budget, subject to the same launch override. The ordinal-synthetic observations come from an explicitly admitted historical campaign. \\
\end{longtable}
}

\paragraph{Software versions.}\label{tab:sources}
Recorded GP environments use BoTorch 0.16.1 or 0.17.2; HEBO uses version 0.3.6. The tested model and acquisition settings are specified above.

\subsection{Execution environment}\label{app:setup}\label{tab:hosts}
GP jobs use CPUs. The 2,000-candidate TabPFN-TR runs on the 21 synthetic benchmarks and 4 categorical engineering problems use NVIDIA L40S GPUs. Earlier records include CPU execution for plain TabPFN and some HEBO-TabPFN runs; single-region TabPFN selects CUDA when available. Pooled timings therefore mix hosts and execution devices; Appendix~\ref{app:walltime} gives their interpretation.
\FloatBarrier

\subsection{Deployment cost}\label{app:walltime}\label{sec:exp3-runtime}\label{sec:res-runtime}
The plain-TabPFN deployment cost over the 33 problems is \rfSecPerIter{} seconds per iteration, taking the median of the per-problem median elapsed times. The timing summarizes recorded deployments across multiple hosts (Appendix~\ref{app:setup}). This measured overhead is not a hardware-controlled speed comparison. No expensive simulator was timed; application use requires measuring proposal overhead against objective cost on the intended deployment.

\section{Statistical models}\label{app:protocol}

The protocol in Section~\ref{sec:app-target} combines shared within-instance targets, paired final responses and per-problem magnitudes to interpret a small engineering suite with heterogeneous response scales. This appendix specifies the response definitions and statistical assumptions; sensitivity checks are in Appendix~\ref{app:robustness}.

The main text uses two complementary outcomes: target attainment against a shared empirical target and paired final response without a threshold.

\subsection{Responses, targets and display rules}\label{app:ybest-metric}\label{app:penalty}\label{app:rank-test-power}\label{app:allpairs}\label{app:pooled-rank}\label{tab:anchors}\label{app:full-method-metrics}\label{app:rank-fields}

We score the best (lowest) scalar benchmark response recorded up to each iteration. For constrained engineering problems, this is the objective with the benchmark's implemented penalty and clipping; for the documented unconstrained synthetic problems, it is the objective. We retain engineering responses as recorded. A missing unconstrained response minimum is reconstructed from objective incumbents only when the two quantities coincide. Runs without a finite response are excluded.

\paragraph{Benchmark response implementation.}
Benchmark-specific normalization, weights and clipping are part of this response definition. A quadratic implementation has the form
\[
 h_c(x)=\operatorname{clip}\!\left(f_c(x)+w_c\sum_j[\widetilde g_{cj}(x)]_+^2,\ell_c,u_c\right),
 \qquad [z]_+=\max(z,0).
\]
The 4 categorical engineering formulations return $\min\{f+10^5\sum_j[\widetilde g_j]_+^2,10^6\}$, with residuals and constants in Appendix~\ref{app:bench-categorical}. The documented speed reducer forms $q=f+10^6\sum_j[g_j]_+^2$, clips finite $q$ to $[-10^6,10^6]$ and maps nonfinite $q$ to $10^6$.

Finite objectives and finite constraint rows with the maximum observed constraint count give
\[
s_j=\max\{Q_{0.9}(|g_j|),10^{-9}\},\quad
M=\max\{Q_{0.9}(|f|),\max f-\min f,1\},\quad B=100M+100.
\]
It forms $q=f+M\sum_j[g_j/s_j]_+$ when the evaluated constraint count matches the calibrated count, clips finite $q$ to $[-B,B]$ and maps nonfinite $q$ to $B$. Catalog indices map to physical values before BOCoDe float32 evaluation. With fewer than 2 usable constraint rows, scales default to 1; with fewer than 2 objective values, $M=1$. Failed domain probes or absent constraint records leave $M=1$, $B=10^6$ and no active scales. Missing or count-mismatched constraint records contribute no penalty; their historical frequency is unknown. Unconstrained functions contribute no penalty, while retaining clipping to $[-10^6,10^6]$ and the positive nonfinite sentinel.

Source inspection identified a common benchmark evaluator within each problem. Re-evaluating available saved proposals did not change fixed-target attainment when trajectories were reconstructed from their first recorded incumbent; this check does not cover initial designs or unavailable historical evaluations.

The configurations defining the fixed empirical targets must cover every problem in their benchmark group with 10 finite response trajectories, each containing all 200 logged iterations. The same eligible configurations define both $f_L=L_{bs}$ and $f_0=U_{bs}$ for each problem--seed instance, using the notation of Section~\ref{sec:app-target}; this target-defining set is distinct from the 13-configuration fitted field. The first log can include a post-initialization proposal. References remain fixed when displayed methods change \citep{more2009benchmarking,dolan2002performance}. The separate confinement campaign has its own references; its TabPFN-TR (2,000) runs also enter the ordinal engineering reference and fitted sets.

The 13-configuration results use these fixed references, with positive denominators. The original eight-method rank comparison in Figure~\ref{fig:rank-wider} uses earlier corpus targets, as stated in its caption. The normalized gap is $(y-f_L)/(f_0-f_L)$ without additional clipping; the attainment rule is defined in Section~\ref{sec:app-target}. Success and gap summaries average seeds within each problem, then weight problems equally. Ranks order final per-problem attainment, average ties and weight problems equally. Configuration coverage and campaign limitations are specified in Appendix~\ref{sec:fw-pr}.

\paragraph{Feasibility.}\label{app:feasibility-gap}
Valid engineering designs require valid discrete choices and satisfaction of every constraint at a stated numerical tolerance. Finite penalties and clipping do not guarantee this \citep{nocedal2006numerical}. Table~\ref{tab:ordinal-raw-references} checks the benchmark formulations, not optimizer incumbents. Pressure head illustrates this limitation: its native penalty response can be lower at an infeasible design than at any design satisfying the benchmark constraints. An infeasible hemispherical design attains response 5725.3768, below the minimum feasible response of 6059.7038 at normalized residual tolerance $10^{-6}$. Consequently, empirical response targets can fall outside the range attainable by feasible designs. Our comparisons retain the native penalty response; assessing feasible design quality requires a separate analysis \citep{yu2025constrained}.

\subsection{Hierarchical attainment model}\label{app:model-spec}\label{sec:s3-model-spec}

For each configuration and problem, we model the number of seeds that attain the fixed target. Let $k_{ac}$ be successes among $n_{ac}$ seeds for configuration $a$ on problem $c$. The 13 configurations contribute 429 configuration--problem blocks and 4,290 runs across 33 problems, with 10 seeds per block. We fit a separate hierarchical Binomial-logistic model to each benchmark group and a separate model to the confinement campaign. Multilevel modelling provides the partial-pooling framework \citep{gelman2007multilevel}; Bayesian algorithm comparison provides related motivation \citep{benavoli2017time}. The likelihood and priors used here are specified below:
\begin{equation}
k_{ac}\sim\mathrm{Binomial}\!\left(n_{ac},\mathrm{logit}^{-1}\!\left(\alpha_a+u_c+v_{ac}\right)\right),
\label{eq:s3-hier}
\end{equation}
Here $\alpha_a$ is the configuration effect, $u_c=\sigma_{\mathrm{problem}}z_c$ the problem effect and $v_{ac}=\sigma_{ac}z_{ac}$ the configuration-by-problem interaction. The complete priors are $\alpha_a\sim\mathcal N(0,5^2)$ (variance as the second argument), $\sigma_{\mathrm{problem}},\sigma_{ac}\sim\mathrm{HalfNormal}(1.5)$ and $z_c,z_{ac}\sim\mathcal N(0,1)$. The Binomial likelihood has no dispersion parameter.

Shared problem and configuration-by-problem effects account for within-problem dependence. Conditional on them, seed trials and Binomial rows are independent. There is no matched-seed effect for dependence between configurations sharing an initialization or random stream; trajectory observations are not separate likelihood records. The paired checks below preserve seed blocks but do not turn this hierarchy into a fully paired model.

Per posterior draw, a configuration's rate is the unweighted mean of $\mathrm{logit}^{-1}(\alpha_a+u_c+v_{ac})$ over the stated observed problems. Attainment-rate differences subtract these rates on the 0--1 rate scale (Section~\ref{sec:app-target}) and report posterior means and central 95\% credible intervals; $P$ denotes the posterior probability of a positive contrast. This estimand uses observed problem effects, not predictions for new applications.

\paragraph{Sampling and checks.}
We sample with NUTS in NumPyro 0.15.3/JAX 0.4.30 using 4 sequential chains, 1,500 warmup and 1,500 retained draws per chain, target acceptance 0.95 and maximum tree depth 10 \citep{hoffman2014nuts}. The 4 benchmark-group fits have no divergences or maximum-depth saturation and maximum rank-normalized/folded $\hat R<1.01$ \citep{vehtari2021rank}. Count-level posterior predictive checks show no obvious mismatch, but do not test the omitted matched-seed dependence.

\subsection{Paired final responses}\label{app:paired-sign}\label{app:uniform-paired}

For methods $A,B$ on problem $c$, $I_c$ contains matched seeds with finite final responses. We compute the mean sign and Bayesian-bootstrap contrast \citep{rubin1981bayesianbootstrap}:
\[
d_c=\frac{1}{|I_c|}\sum_{s\in I_c}\operatorname{sign}(y_{Acs}-y_{Bcs}),\qquad
D^{(b)}=\sum_{c=1}^C w_c^{(b)}d_c,\quad w^{(b)}\sim\operatorname{Dirichlet}(1,\ldots,1).
\]
The estimate weights problem means equally; 50,000 draws give the 2.5th and 97.5th percentiles. Exact ties contribute 0. Since negative favors $A$ for minimization, table signs are reversed so positive favors the first configuration. Table~\ref{tab:uniform-paired-main} also resamples paired seeds within fixed problems, or problems followed by paired seeds, using 50,000 draws and percentile 95\% intervals \citep{efron1979bootstrap}. All named comparisons have complete paired support. These scopes respectively vary observed problem weights, finite-run outcomes and observed suite composition; they reuse the same runs and do not supply independent applications.

\subsection{Uncertainty in attainment curves}\label{app:attainment-bands}
Figure~\ref{fig:success-restored} uses 50,000 bootstrap replicates. Each replicate draws as many problem slots as the group contains, with replacement, then draws 10 complete seed trajectories with replacement within each selected slot. The same resampled problem and seed indices are used for all configurations and iterations; empirical targets remain fixed. Lines are the observed equal-problem means, and shading gives pointwise 2.5th and 97.5th percentiles \citep{efron1979bootstrap}. These bands describe resampling uncertainty over the observed problems and seeds; they do not provide simultaneous coverage over iterations.

\subsection{Numerical summaries of the main comparisons}\label{app:headline-comparisons}

Table~\ref{tab:observed-attainment} reports the observed mean attainment and 95\% bootstrap intervals for every displayed configuration; the fitted contrasts below quantify uncertainty in the named comparisons.

\begin{table}[!htbp]
\centering\footnotesize
\caption{Observed target attainment at the final evaluation budget. Entries give mean [95\% bootstrap confidence interval], all in percent. Means weight problems equally, with 10 seeds per problem; intervals use the same problem-and-seed resampling as Figure~\ref{fig:success-restored} (Appendix~\ref{app:attainment-bands}). Engineering attainment uses the benchmark penalty response and does not certify feasibility.}
\label{tab:observed-attainment}
\begin{tabular}{@{}p{4.2cm}rrrr@{}}
\toprule
Configuration & Ord. engineering & Ord. synthetic & Cat. engineering & Cat. synthetic\\
 & (8 problems) & (15 problems) & (4 problems) & (6 problems)\\
\midrule
GP & 31.3 [11.3, 53.8] & 30.0 [11.3, 51.3] & 25.0 [0.0, 70.0] & 40.0 [6.7, 75.0]\\
TabPFN & 53.8 [26.3, 81.3] & 32.7 [14.7, 53.3] & 22.5 [0.0, 67.5] & 45.0 [15.0, 76.7]\\
GP-TR (2,000) & 36.3 [13.8, 61.3] & 44.0 [27.3, 62.0] & 40.0 [7.5, 75.0] & 51.7 [21.7, 81.7]\\
TabPFN-TR (2,000) & 52.5 [23.8, 81.3] & 36.0 [20.7, 53.3] & 27.5 [2.5, 62.5] & 48.3 [25.0, 73.3]\\
HEBO-GP & 62.5 [35.0, 87.5] & 64.7 [44.7, 83.3] & 62.5 [35.0, 90.0] & 96.7 [86.7, 100.0]\\
HEBO-TabPFN & 77.5 [51.3, 96.3] & 64.7 [44.7, 83.3] & 65.0 [30.0, 97.5] & 58.3 [43.3, 73.3]\\
Warped GP & 41.3 [20.0, 63.8] & 32.0 [12.7, 53.3] & 25.0 [0.0, 70.0] & 48.3 [16.7, 81.7]\\
GP trust-region MACE (Pareto-front selection) & 46.3 [18.8, 73.8] & 39.3 [22.7, 57.3] & 50.0 [20.0, 80.0] & 45.0 [16.7, 75.0]\\
GP trust-region MACE (NSGA-II search) & 40.0 [15.0, 66.3] & 43.3 [26.7, 60.7] & 42.5 [10.0, 77.5] & 45.0 [16.7, 75.0]\\
TabPFN-TR-MACE (Sobol) & 53.8 [31.3, 75.0] & 54.0 [34.7, 73.3] & 55.0 [27.5, 82.5] & 53.3 [28.3, 78.3]\\
TabPFN-TR-MACE (NSGA-II) & 66.3 [41.3, 88.8] & 65.3 [47.3, 82.0] & 67.5 [45.0, 87.5] & 63.3 [36.7, 86.7]\\
HEBO-GP (documented 25-generation search budget) & 56.3 [28.8, 81.3] & 64.0 [46.0, 81.3] & 52.5 [12.5, 92.5] & 73.3 [40.0, 100.0]\\
HEBO-TabPFN (documented 25-generation search budget) & 82.5 [61.3, 97.5] & 68.0 [51.3, 84.0] & 70.0 [35.0, 97.5] & 73.3 [41.7, 100.0]\\
\bottomrule
\end{tabular}
\end{table}

One treatment difference bears on the categorical reversal in the 13-configuration field. HEBO declares every variable as an integer index, so HEBO-TabPFN is the only TabPFN configuration that receives no explicit categorical metadata (Table~\ref{tab:treatment}). On the categorical groups it therefore runs without the native categorical handling this paper argues for, which may contribute to the reversal. The within-HEBO TabPFN--GP contrast is unaffected, since the GP configurations use numerical indices throughout.

Table~\ref{tab:headline-target-comparisons} reports fitted attainment-rate differences; Table~\ref{tab:uniform-paired-main} reports the complementary balance of final-response wins and losses.

\begin{table}[htbp]
\centering\footnotesize
\caption{Primary target-attainment contrasts for the 4 benchmark groups, with equal problem weighting. Positive favors the first named configuration. Entries are fitted attainment-rate differences and central 95\% credible intervals; targets are fixed within each group.}
\label{tab:headline-target-comparisons}
\begin{tabular}{@{}p{3cm}p{5cm}rr@{}}
\toprule
Group & Comparison & Mean & Central 95\% interval\\
\midrule
OPC engineering & Plain TabPFN--GP & \pOrdPlainMean{} & \pOrdPlainCI{}\\
& HEBO TabPFN--GP & \pOrdHeboSwapMean{} & \pOrdHeboSwapCI{}\\
& HEBO-TabPFN--plain TabPFN & \pOrdHeboPFNMean{} & \pOrdHeboPFNCI{}\\
& HEBO-GP--plain GP & \pOrdHeboGPMean{} & \pOrdHeboGPCI{}\\
OPC synthetic & Plain TabPFN--GP & \pOrdCtrlPlainMean{} & \pOrdCtrlPlainCI{}\\
& HEBO TabPFN--GP & \pOrdCtrlHeboSwapMean{} & \pOrdCtrlHeboSwapCI{}\\
& HEBO-TabPFN--plain TabPFN & \pOrdCtrlHeboPFNMean{} & \pOrdCtrlHeboPFNCI{}\\
& HEBO-GP--plain GP & \pOrdCtrlHeboGPMean{} & \pOrdCtrlHeboGPCI{}\\
CPC engineering & Plain TabPFN--GP & \pCatPlainMean{} & \pCatPlainCI{}\\
& HEBO TabPFN--GP & \pCatHeboSwapMean{} & \pCatHeboSwapCI{}\\
& HEBO-TabPFN--plain TabPFN & \pCatHeboPFNMean{} & \pCatHeboPFNCI{}\\
& HEBO-GP--plain GP & \pCatHeboGPMean{} & \pCatHeboGPCI{}\\
CPC synthetic & Plain TabPFN--GP & \pCatCtrlPlainMean{} & \pCatCtrlPlainCI{}\\
& HEBO TabPFN--GP & \pCatCtrlHeboSwapMean{} & \pCatCtrlHeboSwapCI{}\\
\bottomrule
\end{tabular}
\end{table}

Plain ordinal TabPFN remains ahead under all 3 summaries. Within HEBO its direction is positive under fixed-suite seed resampling but unresolved under problem reweighting or resampled composition. HEBO-to-plain improvements remain positive under all 3 scopes on both engineering groups and ordinal synthetic benchmarks; each categorical engineering configuration wins 38 of 40 pairs and loses 2.

\begin{table}[htbp]
\centering\footnotesize
\setlength{\tabcolsep}{3pt}
\caption{Paired final-response win--loss balance, with equal problem weighting. Positive favors the first configuration. The first central 95\% interval reweights problems by Bayesian bootstrap; the other 2 are percentile intervals from paired-seed resampling within fixed problems, or problems followed by paired seeds.}
\label{tab:uniform-paired-main}\label{tab:paired-seed-sensitivity}
\begin{tabular}{@{}p{2.5cm}p{3.2cm}rrrr@{}}
\toprule
Group & Comparison & Mean & \shortstack{Problem\\reweighting} & \shortstack{Fixed-suite\\paired seeds} & \shortstack{Problems then\\paired seeds}\\
\midrule
OPC engineering & Plain TabPFN--GP & $+0.550$ & $[+0.284,+0.792]$ & $[+0.438,+0.650]$ & $[+0.250,+0.838]$\\
 & HEBO TabPFN--GP & $+0.388$ & $[-0.165,+0.803]$ & $[+0.300,+0.475]$ & $[-0.175,+0.875]$\\
 & HEBO-TabPFN--plain TabPFN & $+0.475$ & $[+0.073,+0.788]$ & $[+0.350,+0.600]$ & $[+0.050,+0.850]$\\
 & HEBO-GP--plain GP & $+0.650$ & $[+0.358,+0.882]$ & $[+0.525,+0.762]$ & $[+0.312,+0.925]$\\
OPC synthetic & Plain TabPFN--GP & $+0.100$ & $[-0.045,+0.220]$ & $[-0.013,+0.213]$ & $[-0.080,+0.273]$\\
 & HEBO TabPFN--GP & $+0.013$ & $[-0.210,+0.256]$ & $[-0.133,+0.147]$ & $[-0.267,+0.293]$\\
 & HEBO-TabPFN--plain TabPFN & $+0.440$ & $[+0.099,+0.717]$ & $[+0.333,+0.533]$ & $[+0.080,+0.747]$\\
 & HEBO-GP--plain GP & $+0.487$ & $[+0.202,+0.734]$ & $[+0.380,+0.593]$ & $[+0.173,+0.767]$\\
CPC engineering & Plain TabPFN--GP & $-0.225$ & $[-0.709,+0.525]$ & $[-0.400,-0.025]$ & $[-0.850,+0.600]$\\
 & HEBO TabPFN--GP & $+0.100$ & $[-0.366,+0.665]$ & $[-0.150,+0.350]$ & $[-0.500,+0.750]$\\
 & HEBO-TabPFN--plain TabPFN & $+0.900$ & $[+0.716,+0.997]$ & $[+0.750,+1.000]$ & $[+0.650,+1.000]$\\
 & HEBO-GP--plain GP & $+0.900$ & $[+0.819,+0.981]$ & $[+0.750,+1.000]$ & $[+0.700,+1.000]$\\
CPC synthetic & Plain TabPFN--GP & $-0.017$ & $[-0.362,+0.372]$ & $[-0.200,+0.167]$ & $[-0.450,+0.417]$\\
 & HEBO TabPFN--GP & $-0.200$ & $[-0.388,-0.054]$ & $[-0.433,+0.033]$ & $[-0.500,+0.100]$\\
 & HEBO-TabPFN--plain TabPFN & $+0.167$ & $[-0.164,+0.393]$ & $[-0.067,+0.400]$ & $[-0.233,+0.533]$\\
 & HEBO-GP--plain GP & $+0.800$ & $[+0.375,+0.994]$ & $[+0.700,+0.900]$ & $[+0.367,+1.000]$\\
\bottomrule
\end{tabular}
\end{table}

\begin{figure}[!htbp]
\centering
\includegraphics[width=\linewidth]{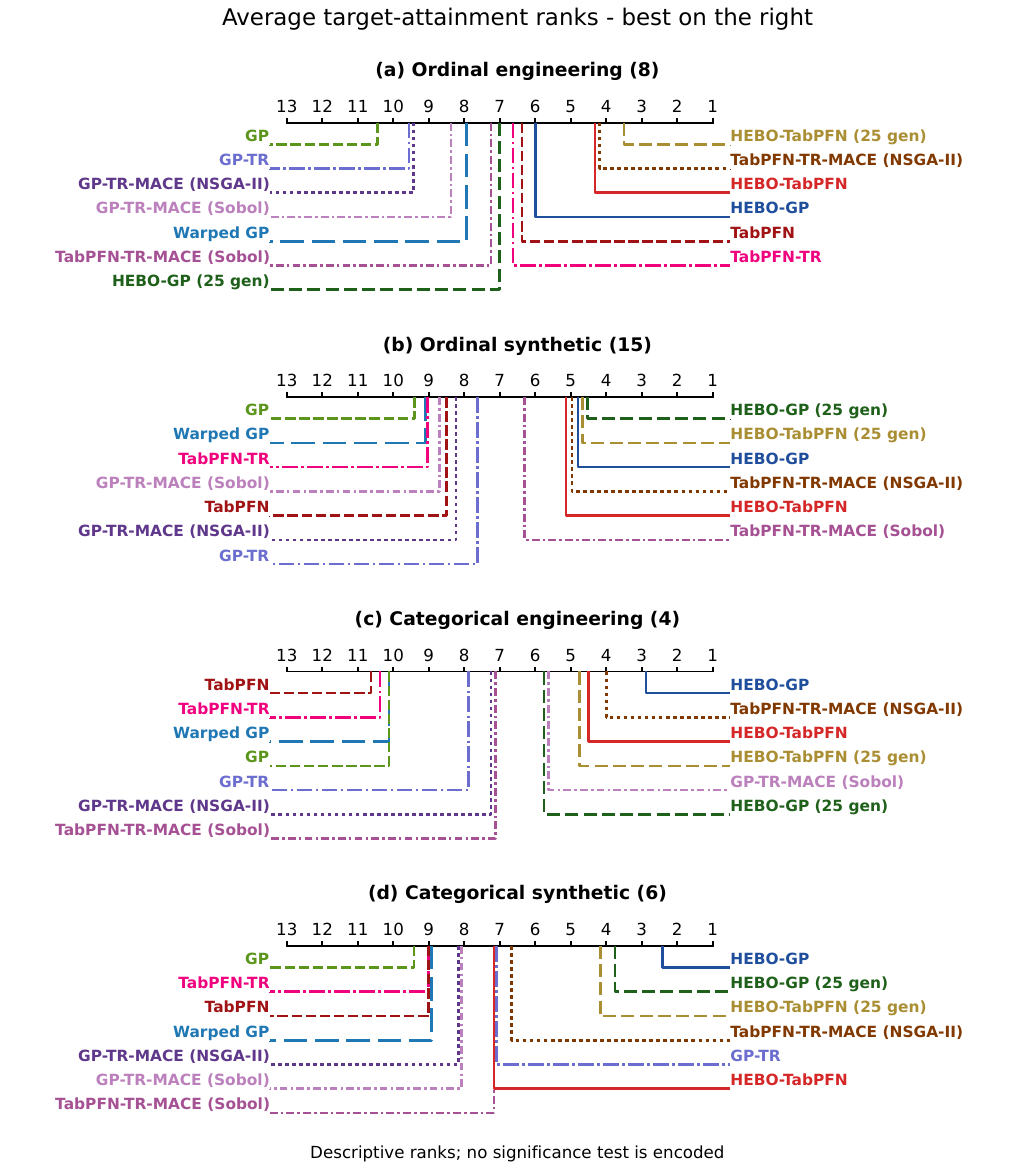}
\caption{Average final-attainment ranks across the selected 13 configurations in each group, using the fixed six-reference targets. Rank 1 is best (right); connectors show mean within-problem ranks, with average ties and equal problem weights. Both principal TR configurations score 2,000 candidates per iteration (Table~\ref{tab:search-configurations}). No significance test is encoded.}
\label{fig:rank-matched}
\end{figure}

\subsection{Configuration ladder}\label{app:component-ladder}

The configuration comparison labels identify these ordered pairs (first minus second):
\begin{itemize}[leftmargin=*]
\item GP input warp: Warped GP minus Plain GP.
\item GP TR acquisition: GP trust-region MACE (Pareto-front selection) minus GP-TR (2,000 candidates).
\item GP candidate search: GP trust-region MACE (NSGA-II search) minus GP trust-region MACE (Pareto-front selection).
\item HEBO-GP budget: HEBO-GP (documented 25-generation search budget) minus HEBO-GP.
\item HEBO-TabPFN budget: HEBO-TabPFN (documented 25-generation search budget) minus HEBO-TabPFN.
\item TabPFN candidate search: TabPFN-TR-MACE (NSGA-II) minus TabPFN-TR-MACE (Sobol).
\item External HEBO versus warped GP: HEBO-GP minus Warped GP.
\end{itemize}
Positive attainment-rate differences favor the first configuration; a native-response win means that the first configuration has the lower final response.

\begingroup
\small
\setlength{\tabcolsep}{4pt}
\setlength{\LTcapwidth}{\linewidth}
\begin{longtable}{@{}>{\raggedright\arraybackslash}p{2.6cm}>{\raggedright\arraybackslash}p{3.5cm}rrr@{}}
\caption{Declared configuration comparisons in the 13-configuration field. Attainment entries are fitted attainment-rate differences [central 95\% credible interval], first minus second. Native W/L/T counts and win--loss balances $D$ use the same orientation; intervals for $D$ are problem-then-paired-seed 95\% bootstrap percentiles on the $[-1,1]$ scale. GP TR acquisition is cross-campaign; candidate-search rows bundle settings. Full configuration settings are in Table~\ref{tab:hp-arms}.}\label{tab:component-contrasts}\\
\toprule Group & Configuration comparison & Attainment & Native W/L/T & Native $D$ [95\% interval]\\
\midrule
\endfirsthead
\multicolumn{5}{l}{\itshape Table~\ref{tab:component-contrasts} continued}\\
\toprule Group & Configuration comparison & Attainment & Native W/L/T & Native $D$ [95\% interval]\\
\midrule
\endhead
Ordinal engineering & GP input warp & $+0.100\;[-0.012,+0.213]$ & 48/10/22 & $+0.475\;[+0.200,+0.738]$\\
Ordinal engineering & GP TR acquisition & $+0.099\;[-0.005,+0.201]$ & 42/33/5 & $+0.113\;[-0.275,+0.488]$\\
Ordinal engineering & GP candidate search & $-0.062\;[-0.163,+0.045]$ & 35/38/7 & $-0.038\;[-0.375,+0.325]$\\
Ordinal engineering & HEBO-GP budget & $-0.062\;[-0.166,+0.045]$ & 32/41/7 & $-0.113\;[-0.425,+0.213]$\\
Ordinal engineering & HEBO-TabPFN budget & $+0.050\;[-0.043,+0.145]$ & 35/29/16 & $+0.075\;[-0.163,+0.325]$\\
Ordinal engineering & TabPFN candidate search & $+0.124\;[+0.010,+0.234]$ & 49/26/5 & $+0.288\;[-0.050,+0.600]$\\
Ordinal engineering & External HEBO versus warped GP & $+0.211\;[+0.097,+0.323]$ & 50/22/8 & $+0.350\;[-0.100,+0.775]$\\
Ordinal synthetic & GP input warp & $+0.020\;[-0.044,+0.086]$ & 43/46/61 & $-0.020\;[-0.187,+0.147]$\\
Ordinal synthetic & GP TR acquisition & $-0.047\;[-0.130,+0.033]$ & 70/80/0 & $-0.067\;[-0.293,+0.173]$\\
Ordinal synthetic & GP candidate search & $+0.041\;[-0.042,+0.122]$ & 75/75/0 & $0.000\;[-0.240,+0.240]$\\
Ordinal synthetic & HEBO-GP budget & $-0.007\;[-0.087,+0.071]$ & 66/84/0 & $-0.120\;[-0.373,+0.133]$\\
Ordinal synthetic & HEBO-TabPFN budget & $+0.033\;[-0.045,+0.113]$ & 93/57/0 & $+0.240\;[-0.013,+0.480]$\\
Ordinal synthetic & TabPFN candidate search & $+0.113\;[+0.031,+0.193]$ & 75/75/0 & $0.000\;[-0.267,+0.267]$\\
Ordinal synthetic & External HEBO versus warped GP & $+0.326\;[+0.256,+0.397]$ & 107/43/0 & $+0.427\;[+0.120,+0.720]$\\
Categorical engineering & GP input warp & $-0.001\;[-0.118,+0.113]$ & 31/8/1 & $+0.575\;[+0.100,+0.975]$\\
Categorical engineering & GP TR acquisition & $+0.098\;[-0.070,+0.267]$ & 26/14/0 & $+0.300\;[-0.050,+0.650]$\\
Categorical engineering & GP candidate search & $-0.073\;[-0.247,+0.094]$ & 19/21/0 & $-0.050\;[-0.400,+0.300]$\\
Categorical engineering & HEBO-GP budget & $-0.100\;[-0.263,+0.065]$ & 13/27/0 & $-0.350\;[-0.750,+0.050]$\\
Categorical engineering & HEBO-TabPFN budget & $+0.050\;[-0.115,+0.210]$ & 19/21/0 & $-0.050\;[-0.450,+0.350]$\\
Categorical engineering & TabPFN candidate search & $+0.124\;[-0.062,+0.305]$ & 24/16/0 & $+0.200\;[-0.300,+0.650]$\\
Categorical engineering & External HEBO versus warped GP & $+0.373\;[+0.225,+0.516]$ & 36/4/0 & $+0.800\;[+0.500,+1.000]$\\
Categorical synthetic & GP input warp & $+0.082\;[-0.029,+0.190]$ & 29/21/10 & $+0.133\;[-0.350,+0.583]$\\
Categorical synthetic & GP TR acquisition & $-0.066\;[-0.194,+0.062]$ & 28/32/0 & $-0.067\;[-0.400,+0.300]$\\
Categorical synthetic & GP candidate search & $0.000\;[-0.130,+0.128]$ & 30/30/0 & $0.000\;[-0.433,+0.500]$\\
Categorical synthetic & HEBO-GP budget & $-0.231\;[-0.309,-0.147]$ & 19/41/0 & $-0.367\;[-0.733,0.000]$\\
Categorical synthetic & HEBO-TabPFN budget & $+0.150\;[+0.017,+0.293]$ & 28/32/0 & $-0.067\;[-0.367,+0.267]$\\
Categorical synthetic & TabPFN candidate search & $+0.101\;[-0.037,+0.237]$ & 24/36/0 & $-0.200\;[-0.600,+0.267]$\\
Categorical synthetic & External HEBO versus warped GP & $+0.480\;[+0.382,+0.570]$ & 47/13/0 & $+0.567\;[+0.033,+0.967]$\\
\bottomrule
\end{longtable}
\endgroup
The additional configurations examine input warping, acquisition selection, candidate search and HEBO search effort. These are exploratory comparisons of complete configurations, not isolated component effects. The TabPFN candidate-search bundle improves fitted target attainment on both ordinal groups, but changes optimizer, effort and the joint discrete neighborhood together; its ordinal synthetic native final-response wins split 75--75. The GP acquisition and candidate-search intervals span zero, and the acquisition comparison uses a control from a different campaign. Zero-spanning intervals do not establish equivalence. Table~\ref{tab:component-contrasts} reports all declared contrasts alongside paired final responses.

\end{document}